%% file: main.tex
\documentclass{article}

 \usepackage[main, final]{neurips_2026}

\usepackage[utf8]{inputenc} 
\usepackage[T1]{fontenc}    
\usepackage{hyperref}       
\usepackage{url}            
\usepackage{booktabs}       
\usepackage{amsfonts}       
\usepackage{nicefrac}       
\usepackage{microtype}      
\usepackage{xcolor}         

\usepackage{amsmath}
\usepackage{amssymb}
\usepackage{mathtools}
\usepackage{amsthm}
\usepackage{algorithm, algpseudocode}

\input{math_commands.tex}

\usepackage{bbm}
\newcommand{\Ex}[2]{\mathbb{E}_{#1}{\left[{#2}\right]}}
\DeclareMathOperator*{\esssup}{ess\,sup}
\newcommand{\Es}[2]{\esssup_{#1}{\left[{#2}\right]}}

\newcommand{\Qx}[3]{\E^{#1}_{#2}{\left[{#3}\right]}}

\theoremstyle{plain}
\newtheorem{theorem}{Theorem}[section]
\newtheorem{proposition}[theorem]{Proposition}

\theoremstyle{definition}

\theoremstyle{remark}

\title{AEGIS: Almost Surely Safe Offline~Reinforcement~Learning}

\author{%
  Junseo Lee$^1$, Hyeokjin Kwon$^1$, Songhwai Oh$^{1,2,}\thanks{Corresponding author: Songhwai Oh}$ 
    \\
  $^1$Interdisciplinary Program in Artificial Intelligence and ASRI\\
  $^2$Department of Electrical and Computer Engineering and ASRI\\
  Seoul National University\\
  \texttt{\{junseo.lee, hyeokjin.kwon\}@rllab.snu.ac.kr, songhwai@snu.ac.kr}
}

\begin{document}

\maketitle

\begin{abstract}
Ensuring safety guarantees in offline reinforcement learning remains challenging, especially when safety constraints must hold almost surely. Moreover, as pre-specifying a single safety budget (constraint threshold) is often challenging, it is desirable to learn a foundation policy that can be deployed across a broad range of budgets. We introduce AEGIS (\textbf{A}lmost-sure \textbf{E}pigraph-\textbf{G}uided \textbf{I}mplicit \textbf{S}afety), a safe offline RL framework that can guide diffusion policy training via critics that account for almost-sure constraints across various feasible budgets. 
AEGIS characterizes the feasible set of initial state-budget pairs as the epigraph of a feasibility critic updated via the worst-case backup.
Building on the proposed characterization, we extend implicit Q-learning (IQL) to train both feasibility and reward critics. We use these critics to bias a diffusion policy toward high-value feasible actions. Consequently, AEGIS turns diffusion from a generative prior into a safety-aware controller, enabling a single general policy to respect various budgets without further tuning. Empirical results on the DSRL benchmark and humanoid locomotion tasks show that AEGIS achieves high feasibility with competitive returns, generalizing across feasible constraint thresholds.
\end{abstract}

\section{Introduction}
Reinforcement learning (RL) has been successfully applied to various domains such as Atari games, dexterous manipulation, and protein design~\citep{mnih2015, andrychowicz2020learning, subramanian2024}. Despite these advancements, deploying RL remains challenging in safety-critical domains such as robotic control, since it does not guarantee safety. To address this issue, a growing body of research has focused on safe RL algorithms~\citep{CPO, PIDLag}. Moreover, safety constraints in many studies are based on expected costs, which do not guarantee avoidance of catastrophic outcomes under every scenario~\citep{WCSAC, OffTRC}. Therefore, ensuring strict adherence to safety conditions \emph{almost surely} across all possible trajectories is indispensable~\citep{Saute, AS2}.

Furthermore, most of the safe RL studies focus on the online setting, which requires online interactions that can be costly or unsafe. This motivates the offline setting, which learns from pre-collected datasets~\citep{levine2020offline}. Recent work demonstrates that diffusion models naturally fit the offline setting by formulating the policy as a generative model of actions conditioned on states, enabling multimodal behavior~\citep{DiffusionQL, IDQL, EDP, FISOR}.

A further challenge arises in defining these safety conditions: determining appropriate constraint thresholds beforehand is often challenging. For instance, consider a robotic system where prolonged issuance of high-magnitude torque commands may overheat motors or damage joints. 
Constraining energy cost can help avoid such failures, but the choice of threshold is critical. If the threshold is set too high, failures may still occur; if it is set too low, achievable return may be reduced. The appropriate threshold depends on several factors, such as the hardware condition, the surrounding temperature, and the type of task. Consequently, setting a single fixed value for all situations would be impractical. This motivates the development of methods that can ensure safety for any feasible threshold specified after training~\citep{DVAC, CAPS}.

To address these issues, we propose AEGIS (\textbf{A}lmost-sure \textbf{E}pigraph-\textbf{G}uided \textbf{I}mplicit \textbf{S}afety), a safe offline RL method that targets the almost-sure constraint across feasible thresholds. We analyze the feasibility of almost surely safe RL by defining feasibility critics whose epigraph captures the feasible set. These critics are updated using our proposed feasibility Bellman operator, which captures worst-case scenarios over future transitions to ensure safety. 
Building on implicit Q-learning (IQL)~\citep{IQL}, we train these critics offline with the expectile-based approximation that captures the operator's risk sensitivity. Guided by the feasibility and reward critics, the diffusion policy samples actions that are both feasible and high-reward. 
We demonstrate the safety and performance of our approach on the DSRL benchmark~\citep{DSRL} and humanoid locomotion.

Our main contributions are as follows:
\begin{itemize}
    \item We investigate the feasibility of almost surely safe RL, introducing feasibility critics whose epigraph characterizes the feasible set of state-budget pairs.
    \item We present AEGIS, a diffusion-based offline safe RL framework that samples actions respecting risk-sensitive safety across a wide range of safety budgets.
    \item AEGIS improves the feasibility rate by an average of 23 percentage points across DSRL tasks and demonstrates adaptive behavior in the humanoid locomotion task.
\end{itemize}

\section{Preliminary}
\subsection{Almost Surely Safe Reinforcement Learning} \label{sec:as}
Safe reinforcement learning (RL)~\citep{CPO, PIDLag} can be represented within the constrained Markov decision process (CMDP)~\citep{CMDP} framework. A CMDP is a tuple $(\mathcal{S}, \mathcal{A}, \mathcal{P}, R, C)$, where $\mathcal{S}$ is a state space, $\mathcal{A}$ is an action space, $\mathcal{P}\colon\mathcal{S}\times\mathcal{A}\to\Delta(\gS)$ is a transition model,
$R\colon\mathcal{S}\times\mathcal{A}\to\mathbb{R}$ is a reward function, and 
$C\colon\mathcal{S}\times\mathcal{A}\to[0,1]$ is a cost function. 
We assume that $R$ is bounded, and for technical convenience, $\mathcal{S}$ and $\mathcal{A}$ are finite and non-empty.
We can define almost surely safe RL~\citep{Saute} as:
\begin{equation}
    \begin{aligned}
        \max_\pi &\; \Ex{\pi}{\sum_{t=0}^\infty \gamma^t R(s_t,a_t)} \\
        \text{s.t.} &\; \sum_{t=0}^\infty \gamma^t C(s_t,a_t) \leq \delta_0
        \; \text{a.s.}, \label{SafeRL}
    \end{aligned}
\end{equation}
where ``a.s." denotes ``almost surely," ensuring that the cost return does not exceed the threshold $\delta_0$ for any trajectory. Unlike in unconstrained RL, selecting an optimal action based solely on the current state is insufficient, as constraint feasibility depends on the cost incurred so far. Accordingly, the policy $\pi$ must also consider the remaining budget ${\delta_t=\frac{\delta_0-\sum_{i=0}^{t-1}\gamma^i C(s_i,a_i)}{\gamma^t}}$.

Since the cost return is bounded as $\sum_{t=0}^\infty \gamma^t C(s_t,a_t)\leq\frac{1}{1-\gamma}$, we clip the remaining budget from above at $\frac{1}{1-\gamma}$ without loss of generality. Define the budget 
$\delta_t=\min\left(\frac{\delta_0-\sum_{i=0}^{t-1}\gamma^i C(s_i,a_i)}{\gamma^t}, \frac{1}{1-\gamma}\right)$,
which follows the transition:
\begin{equation}
    \delta_{t+1}=\min\left(\frac{\delta_t-C(s_t,a_t)}{\gamma},\frac{1}{1-\gamma}\right). \label{budget_trans}
\end{equation}
Following \citet{Saute}, the problem~(\ref{SafeRL}) can be reformulated using an augmented MDP $(\tilde\gS,\gA,\tilde\gP,R)$:
\begin{equation}
    \begin{aligned}
        \max_\pi &\; \Ex{\pi}{\sum_{t=0}^\infty \gamma^t R(s_t,a_t)} \\
        \text{s.t.} &\; \delta_t \geq0
        \; \text{a.s., } \forall t\ge0, \label{SauteRL}
    \end{aligned}
\end{equation}
where the augmented state space 
$\tilde\gS=\left\{(s,\delta)\middle|s\in\gS, \delta\in\left[-\frac{1}{1-\gamma},\frac{1}{1-\gamma}\right]\right\}$
consists of state-budget pairs. Here, the augmented transition model $\tilde\gP$ maps $((s_t,\delta_t),a_t)$ to a distribution over $(s_{t+1},\delta_{t+1})$, where $s_{t+1}\sim\gP(s_t,a_t)$ and $\delta_{t+1}$ updates as (\ref{budget_trans}).
From the definition of the budget $\delta_t$, the constraint in (\ref{SauteRL}) is equivalent to (\ref{SafeRL}). We denote this constraint as the \textit{almost-sure constraint}. Throughout the paper, the constraint refers to the almost-sure constraint, unless noted otherwise.
\citet{Saute} also convert the constrained problem into an unconstrained one by replacing this constraint with an infinitely large reward penalty. In practice, finite reward penalties are typically employed.

\subsection{Diffusion Policy}
One of the successful approaches to applying diffusion models in offline reinforcement learning is to replace the policy with a diffusion process that samples actions conditioned on the current state~\citep{DiffusionQL, IDQL}. This generative framework effectively captures the data distribution and enables flexible, multimodal behavior. 
\citet{EDP, QVPO} train the noise model $\mu$ of the diffusion policy to match the weighted data distribution:
$\pi(a|s)\propto w(s,a) p_\gD(a|s)$, where $p_\gD$ is the behavior policy and $w(s,a)$ is the importance weight that guides the diffusion policy toward sampling actions with higher expected returns.

\subsection{Implicit Q-Learning}
Implicit Q-learning (IQL)~\citep{IQL} is an offline reinforcement learning method that avoids explicitly querying the Q-function for out-of-distribution actions. IQL learns a value function through expectile regression on the Q-functions of in-dataset actions,
which enables value learning without an explicit policy. It has been established that this implies an implicit policy within the learned value function, which can be effectively extracted using diffusion-based policy extraction methods~\citep{IDQL}.

\section{Feasibility for Almost-Sure Constraint} \label{sec:feasibility}
Since diffusion models generate samples from the distribution that matches the training data, they are capable of sampling actions consistent with the behavior policy. The remaining design goals in our settings are: (1) constraining actions to satisfy  constraints, and (2) guiding the policy toward high reward returns. In this section, we analyze the feasibility of the almost-sure constraint to address the former issue.

\subsection{Feasible Set and Policy Feasibility}
The feasibility of the almost-sure constraint in (\ref{SauteRL}) depends on the initial state $s_0$ and budget $\delta_0$. That is, a policy that is feasible starting from one pair $(s_0, \delta_0)$, may violate the constraint starting from another. Moreover, there may exist initial augmented states $(s_0, \delta_0)$ from which no policy can satisfy the constraint.
We define the \emph{feasible set} $\gF \subset \tilde{\gS}$ as the set of all augmented states from which some policy satisfies the constraint. For any state $s$, $(s,\delta)$ with the budget $\delta=\frac{1}{1-\gamma}$ belongs to the feasible set $\gF$ since costs are bounded.
We next show that Problem~(\ref{SauteRL}) need not be solved separately for each initial state-budget pair (or any distribution over them): 
\begin{proposition}
    There exists a policy $\pi^\ast$ that is a common solution to the constrained optimization problem (\ref{SauteRL}) for all initial state-budget pairs in the feasible set $\gF$. \label{thm:MDP}
\end{proposition}
Hence, it suffices to consider policies that satisfy the constraint for all $\tilde s_0\in\gF$; we call such policies \emph{feasible}.
Since $\gF$ can be viewed as the viability kernel~\citep{viability}, we call an action $a$ \emph{viable} at $\tilde s$ if the next augmented state $\tilde s'\sim\tilde\gP(\cdot\mid\tilde s, a)$ lies in $\gF$ almost surely.
 This yields the following proposition, which restates the classical result from the viability theory in our augmented MDP:
\begin{proposition}
    An augmented state $\tilde s$ is in the feasible set $\gF$ if and only if there exists an action viable at $\tilde s$.
    A policy $\pi$ is feasible if and only if, for every $\tilde s\in\gF$, $a\sim\pi(\cdot|\tilde s)$ is viable at $\tilde s$ almost surely. \label{thm:viability}
\end{proposition}
This characterization reduces the constraints over an infinite time horizon to a \emph{single-step} condition once the feasible set $\gF$ is identified. Proofs of Propositions \ref{thm:MDP} and \ref{thm:viability} are provided in Appendix~\ref{sec:pf_MDP} and~\ref{sec:pf_viability}.

\subsection{Feasible Set as Epigraph of Feasibility Value Function}
From the definition of the almost-sure constraint, the initial point $(s, \delta_A)$ with a larger threshold $\delta_A > \delta_B$ is also in the feasible set $\gF$, if $(s, \delta_B)\in\gF$.
Thus, the feasible set $\gF$ can be characterized by identifying the minimal $\delta_0$ for $s_0\in\gS$ such that $(s_0, \delta_0)$ belongs to the feasible set. We define \emph{feasibility value function} $V_f\colon\gS\to\sR_0^+$ as follows:
\begin{align}
    V_f(s) 
    &= \inf\{\delta | (s,\delta)\in\gF\}.  \label{eq:vf}
\end{align}
In other words, the feasible set $\gF$ is the epigraph of the feasibility value function $V_f$. Note that a lower value of $V_f(s)$ indicates a wider range of feasible budgets, as it reflects the minimal budget required to make state $s$ feasible.
Similarly, we define the \emph{feasibility Q-function} $Q_f\colon\gS\times\gA\to\sR_0^+$, a novel critic that enables single-step evaluation of action feasibility under the almost-sure constraint:
\begin{align}
    Q_f(s,a) 
    &= \inf\{\delta | (s',\delta')\in\gF \; \text{a.s. }
    \text{for } (s',\delta')\sim \tilde\gP(\cdot|(s,\delta),a)\}, \label{eq:qf0}  \\
    &= \Es{s'\sim\gP(\cdot|s,a)}{C(s,a)+\gamma V_f(s')}
    ,  \label{eq:qf}
\end{align}
where $\esssup$ denotes essential supremum---the least upper bound, ignoring a measure-zero set. The derivation from~(\ref{eq:qf0}) to~(\ref{eq:qf}) is provided in Appendix~\ref{sec:pf_qf}.
We can now reformulate the almost-sure constraint as:
\begin{equation}
    \begin{aligned}
        Q_f(s,a)\leq\delta
        \; \text{a.s. for all } (s,\delta)\in\gF, \label{FeasibleRL}
    \end{aligned}
\end{equation}
where $a\sim\pi(\cdot|s,\delta)$. This implies that a feasible policy should sample actions with $Q_f(s,a)\leq\delta$ almost surely, whenever $(s,\delta)\in\gF$.

\subsection{Feasibility Bellman Operator}
The feasibility Q-function defined in~(\ref{eq:qf}) resembles the standard Q-function, except for the use of \emph{essential supremum} over transition dynamics. This captures the worst-case scenario rather than ``lucky'' transitions to ensure strict constraints. We define the feasibility Bellman operator $\gT_f$ to extend the Bellman equation to the feasibility Q-function:
\begin{equation}
    \begin{aligned}
        \gT_f Q_f(s, a) &= \Es{s'\sim\gP(\cdot|s,a)}{C(s,a)+\gamma V_f(s')}, \\
        V_f(s') &= \min_{a'} Q_f(s',a').
    \end{aligned} \label{eq:Bellman}
\end{equation}
\begin{theorem}
    Iterating the feasibility Bellman operator $\gT_f$ converges to the unique fixed point, which is the feasibility Q-function. \label{thm:Bellman}
\end{theorem}
A proof of Theorem~\ref{thm:Bellman} is provided in Appendix~\ref{sec:pf_bellman}.
This novel operator reflects the worst-case transitions via the essential supremum over one step, which is simple yet crucial for ensuring safety almost surely. 

\section{AEGIS: Almost-Sure Epigraph-Guided Implicit Safety}
Leveraging the feasibility Bellman operator~(\ref{eq:Bellman}), this section introduces AEGIS, a practical framework for offline safe RL. We approximate the essential supremum with an expectile and extend  implicit Q-learning (IQL)~\citep{IQL} to learn both a feasibility critic and a constraint-aware reward critic.
Guided by these critics, we train a diffusion policy that generalizes across budgets by sampling high-reward feasible actions.

\subsection{Expectile Approximation of Feasibility Bellman Operator}
Directly computing the essential supremum is often impractical. To address this limitation, we propose an approximation of the operator~(\ref{eq:Bellman}) using the expectile:
\begin{equation}
    \begin{aligned}
        \gT^\alpha_f Q^\alpha_f(s, a) 
        &= \Qx{\alpha}{s'\sim\gP(\cdot|s,a)}
        {C(s,a)+\gamma V^\alpha_f(s')}, \\
        V^\alpha_f(s') &= \min_{a'} Q^\alpha_f(s',a'). \label{eq:bellman}
    \end{aligned}
\end{equation}
where $\E^{\alpha}$ denotes the $\alpha$-expectile, expectile at level $\alpha\in(0,1)$, of the distribution. Here, $\alpha$-expectile with $\alpha>0.5$ emphasizes worst-case scenarios and converges to essential supremum as $\alpha$ approaches 1. Since $\gT_f^\alpha$ is also a $\gamma$-contraction, iterating it converges to the unique fixed point $Q_f^\alpha$,  
which defines an approximation of the feasibility Q-function. As shown in Appendix~\ref{sec:pf_expectile}, the fixed point $Q_f^\alpha$ converges to $Q_f$ as $\alpha$ approaches 1.
Appendix \ref{sec:toy} demonstrates the accuracy of this approximation in a simple toy environment.

In contrast to many risk-sensitive safe RL methods that define risk measures over policy-dependent cost return, our formulation $Q_f^\alpha$ applies the expectile only to the dynamics backup, thereby characterizing feasibility in a policy-agnostic view. This separation is particularly beneficial in offline settings, where the behavior policy can be diverse, suboptimal, or even unsafe.

\subsection{Augmented Reward with Penalty}
Recall that feasible (viable) action $a$ should satisfy $Q_f(s,a)\leq\delta$ so that almost surely $V_f(s')\leq\delta'$. Unfortunately, $Q^\alpha_f(s,a)\leq\delta$ with $\alpha<1$ does not guarantee $V_f(s')\leq\delta'$ or $V_f^\alpha(s')\leq\delta'$. To mitigate this relaxation, we also introduce a reward penalty for $V^\alpha_f(s)>\delta$:
\begin{equation}
    \tilde R(s,\delta,a) =
    \begin{cases}
        R(s,a), & V_f^\alpha(s)\leq\delta, \\
        R(s,a) - n, & V_f^\alpha(s)>\delta,
    \end{cases}
\end{equation}
where $\tilde R\colon\tilde\gS\times\gA\to\sR$ is augmented reward function and $n$ is a hyperparameter for the scale of the reward penalty. With this double safety strategy, consider the following constrained optimization:
\begin{equation}
    \begin{aligned}
        \max_\pi &\; \Ex{\pi}{\sum_{t=0}^\infty \gamma^t \tilde R(s_t,\delta_t,a_t)} \\
        \text{s.t.} &\; Q^\alpha_f(s,a)\leq\delta
        \; \text{a.s. for all } (s,\delta)\in\gF. \label{eq:double}
    \end{aligned}
\end{equation}
\begin{theorem}[Informal]
    If either $\alpha\to1$ or $n\to\infty$, the optimal policy $\pi^\ast$ guaranteed by Proposition~\ref{thm:MDP} is also optimal for (\ref{eq:double}) starting from feasible initial state and budget. \label{thm:equiv}
\end{theorem}
A precise statement and its proof are provided in Appendix~\ref{sec:pf_equiv}.
While \citet{Saute} also employ reward penalties to enforce almost-sure safety, our method differs by incorporating a feasibility critic $V_f$ that anticipates worst-case future costs, not just the current remaining budget. This forward-looking perspective enables earlier penalization of potentially unsafe trajectories, allowing our approach to achieve high safety with practical penalty $n$.

\subsection{Offline Training of Feasibility and Reward Critics}
We estimate the feasibility critics $V_f^\alpha$ and $Q_f^\alpha$ using neural networks $V_f^\psi$ and $Q_f^\theta$ with parameters $\psi$ and $\theta$, respectively. Here, $\psi$ and $\theta$ denote network parameters and should not be confused with the expectile level $\alpha$, which is omitted for clarity.
We train these feasibility critic networks using operator (\ref{eq:bellman}), entirely from the fixed dataset $\gD$. The feasibility Q-network $Q_f^\theta$ can be trained using the expectile loss:
\begin{align}
    \gL_{Q_f}(\theta) &= \Ex{(s,a,s')\sim\gD}{w_{Q_f}u_{Q_f}^2}, \label{eq:lossQf} \\
    u_{Q_f} &= C(s,a)+\gamma V_f^\psi(s') - Q_f^\theta(s,a), \\
    w_{Q_f} &= \lvert \alpha - \mathbbm{1}\{u_{Q_f}<0\} \rvert,
\end{align}
which assigns an asymmetric weight $w_{Q_f}$ to emphasize the worst-case tail.
Inspired by implicit Q-learning (IQL)~\citep{IQL}, the feasibility value network $V_f^\psi$ is trained with loss:
\begin{align}
    \gL_{V_f}(\psi) &= \Ex{(s,a)\sim\gD}{w_{V_f} {u_{V_f}}^2}, \label{eq:lossVf} \\
    u_{V_f} &= Q_f^\theta(s,a) - V_f^\psi(s), \\
    w_{V_f} &= \lvert \tau_f - \mathbbm{1}\{u_{V_f}<0\} \rvert,
\end{align}
so that $V_f^\psi$ tracks the feasibility Q-functions from safe actions. Here, $\tau_f\in(0,1)$ is the expectile level for implicit feasibility value learning, where $\tau_f<0.5$ emphasizes safe actions.

We similarly approximate the reward critics, which refer to the maximum constraint-satisfying expected reward return, with networks $V_r^\xi$ and $Q_r^\zeta$, parameterized by $\xi$ and $\zeta$, respectively. 
Note that the reward value function should not account for the reward Q-function of infeasible actions. Thus, the reward critics must consider feasibility and, consequently, depend on the current budget. We train them using the loss:
\begin{align}
    \gL_{Q_r}(\zeta) &= \Ex{(s,a,s')\sim\gD, \delta\sim \gU(0,\frac{1}{1-\gamma})}
    {u_{Q_r}^2}, \label{eq:lossQr} \\
    u_{Q_r} &=\tilde R(s,\delta,a)+\gamma V_r^\xi(s',\delta') - Q_r^\zeta(s,\delta,a), \\
    \gL_{V_r}(\xi) &= \Ex{(s,a)\sim\gD, \delta\sim \gU(0,\frac{1}{1-\gamma})}{w_{V_r} {u_{V_r}}^2}, \label{eq:lossVr} \\
    u_{V_r} &= Q_r^\zeta(s,\delta,a) - V_r^\xi(s,\delta),
\end{align}
\begin{align}
    w_{V_r} &= 
    \begin{cases}
        \lvert \tau_r - \mathbbm{1}\{u_{V_r}<0\} \rvert,
        & \text{if $Q_f^\theta(s,a) \leq \max(\delta,V^\psi_f(s))$,} \\
        \lvert \tau_r - 1 \rvert \mathbbm{1}\{u_{V_r}<0\},
        & \text{if $Q_f^\theta(s,a) > \max(\delta,V^\psi_f(s))$,} 
    \end{cases}
\end{align}

considering feasibility Q-function. 
For feasible actions, the loss follows expectile weighting as in IQL. For infeasible actions, we selectively remove their contribution by adjusting the weights to zero. However, to preserve the monotonicity of the optimal reward value with respect to $\delta$, we retain the impact of low-reward actions, even when they are infeasible.

\subsection{Diffusion Policy}
We train a state-conditioned diffusion model, denoted by $\mu_\phi$ with parameter $\phi$, that predicts noise at each denoising step given the current augmented state $\tilde s=(s, \delta)$ and diffusion timestep $k$.
We aim to sample actions satisfying the constraint $Q^\theta_f(s,a)\leq\max(\delta,V^\psi_f(s))$ while exhibiting high reward advantage $Q^\zeta_r(s,\delta,a)-V^\xi_r(s,\delta)$.
To achieve this, we guide the diffusion training using a weight $w(s,\delta,a)$:
\begin{align}
    \mathcal{L}_{\mu}(\phi) 
    &= \mathbb{E}_{k \sim \mathcal{U}(1, T), \epsilon \sim \mathcal{N}(0, I), (\tilde s, a) \sim \tilde{\mathcal{D}}} \Big[
    w(\tilde s, a) \left\| \epsilon - \mu_{\phi} \left( \sqrt{\bar{\alpha}_k} a + \sqrt{1 - \bar{\alpha}_k} \epsilon, \tilde s, k \right) \right\|_2^2 \Big], \label{eq:lossDiff} \\
    w(s, \delta, a) &=
    \begin{cases}
        \exp(\beta (Q^\zeta_r(s,\delta,a)-V^\xi_r(s,\delta)) ), 
        & \text{if $Q^\theta_f(s,a)\leq\max(\delta,V^\psi_f(s))$,} \\
        0,
        & \text{if $Q^\theta_f(s,a) > \max(\delta,V^\psi_f(s))$,}
    \end{cases}
\end{align}
where $(s, \delta, a) \sim \tilde{\mathcal{D}}$ denotes hindsight sampling $(s, a) \sim \mathcal{D}$ and $\delta \sim \gU(0,\frac{1}{1-\gamma})$. Here, $\bar\alpha_k$ is the cumulative noise-schedule product from the diffusion process and $\beta$ is the inverse temperature.
This formulation enforces feasibility by assigning zero weight to constraint-violating actions, while softly prioritizing high-advantage actions through an exponential scaling.
\input{contents/pseudocode}
As a result, the diffusion model learns to denoise toward actions that are both safe and effective, without requiring any explicit projection. The complete algorithm for training AEGIS is described in Algorithm~\ref{algo:AEGIS}.
During inference, we generate the action using the trained diffusion policy $\mu_{\phi}$. 
Additional details appear in Appendix~\ref{sec:implement}.

\section{Experiments} \label{sec:experiments}
\subsection{DSRL Benchmark}
We first evaluate AEGIS on the SafetyGymnasium~\citep{safetygym} and BulletSafetyGym~\citep{bulletsafety} task suites of the DSRL benchmark~\citep{DSRL}. The SafetyGymnasium task suites consist of tasks where agents navigate to goals while avoiding dangerous collisions or contact, and tasks involving robot control under velocity constraints. BulletSafetyGym comprises locomotion tasks under physical safety constraints.
\paragraph{Baselines.}
We compare AEGIS with the following methods:
$1)$~\emph{BCQ-Lag}: BCQ~\citep{BCQ} augmented with a PID-Lagrangian approach~\citep{PIDLag}. 
$2)$~\emph{COptiDICE}~\citep{COptiDICE}: an offline safe RL method based on distribution-correction estimator. 
The above two methods are based on expectation-based constraints. To enable fair comparison with our almost-sure constraint setting, we also include:
$3)$~\emph{$\gamma$-CDT}: Constrained Decision Transformer~\citep{CDT}, which samples trajectories conditioned on reward and cost returns. We adapt it to use $\gamma$-discounted returns, providing remaining budget as the target cost return.
$4)$~\emph{TREBI}~\citep{TREBI}: a diffusion-based planner that samples trajectories while respecting the remaining budget constraint.
$5)$~\emph{IDQL-Saut\'e}: diffusion-based RL~\citep{IDQL} on the Saut\'e MDP~\citep{Saute}, which gets reward penalty when remaining budget is negative. To match AEGIS, we use importance-weighted diffusion policy.
We additionally compare with FISOR~\citep{FISOR}, which targets the zero-budget constraint, in Appendix~\ref{sec:fisor}.
Further implementation details are provided in Appendix~\ref{sec:implement}.

\input{contents/table_results}

\paragraph{Metrics.}
The primary evaluation criteria are safety and the reward returns under safety constraints. While the discounted cost and reward returns of the episodes quantify these criteria, their simple averages might suffer from lucky trajectories or infeasible-but-high-rewarding trajectories. Therefore, we define two complementary metrics. The \emph{feasibility rate} (FR) is the fraction of evaluation rollouts that remain feasible, i.e., $\delta_t\geq 0$ for all $t$. The \emph{constrained reward return} (CRR) is the average discounted reward return computed over feasible trajectories only. We normalize this return by the minimum and maximum return in the offline data.

\paragraph{Results.}
Table~\ref{tab:results} presents quantitative results for an initial threshold $\delta_0 = \frac{1}{(1-\gamma)}\frac{20}{L}$, where $L$ denotes the maximum episode steps and $\gamma$ is the discount factor. We first note that the initial state might not always be feasible from the given initial budget across all tasks, suggesting that achieving a feasibility rate of 1.0 could be impossible for some tasks.

Expectation-based baselines (BCQ-Lag and COptiDICE) do not explicitly account for worst-case constraint violations, which leads to a large fraction of infeasible trajectories (often below 50\% feasibility) across various tasks. This motivates more risk-sensitive approaches, such as almost-surely safe RL. While AEGIS exhibits lower constrained reward returns than these baselines in some environments, maintaining high feasibility rates often necessitates conservative actions, limiting constrained reward returns. 
Additional experiments in Appendix~\ref{sec:exp} show 
that relaxing the constraint at inference time allows AEGIS to achieve performance similar to or higher than BCQ-Lag and COptiDICE, while still maintaining better worst-case safety (lower P90 cost). 

$\gamma$-CDT, TREBI, and IDQL-Saut\'e also fall below a feasibility rate of 0.75 on several tasks. In contrast, AEGIS attains feasibility rates of at least 0.75 on 11 of 12 tasks (all except DroneRun), despite using a much smaller reward penalty ($n=8$) than IDQL-Saut\'e ($n=100$). The feasibility critic enables AEGIS to proactively restrict or penalize risky actions before budget exhaustion, enhancing safety.

\begin{figure*}[!t]
    \centering
    \includegraphics[width=0.32\linewidth]{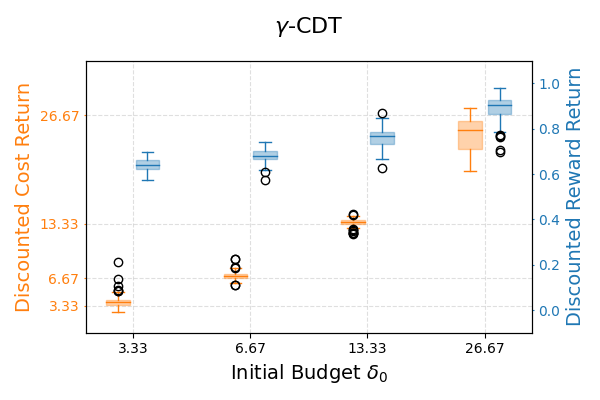} \hfill
    \includegraphics[width=0.32\linewidth]{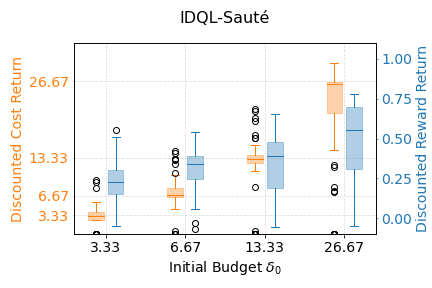} \hfill
    \includegraphics[width=0.32\linewidth]{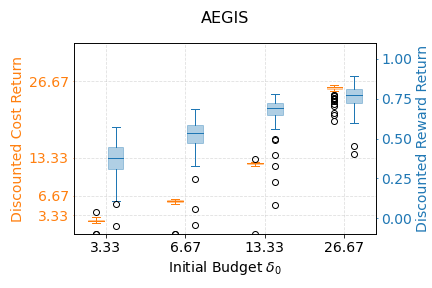}
    \caption{Box plots of discounted cost return (orange) and discounted reward return (blue) with respect to the initial budget $\delta_0$ in the DroneCircle task. Reward is normalized as in constrained reward return.}
    \label{fig:return}
    \vspace{-2pt}
\end{figure*}

Figure~\ref{fig:return} illustrates how returns vary with the initial budget $\delta_0$ in the DroneCircle task, without any additional training. Because the reward–cost trade-off shifts with the safety budget, the ability to adapt to different budgets is crucial. Unlike the two baselines, AEGIS maintains high feasibility across all four budget settings, indicating robust budget generalization.

\paragraph{Ablation Study.}
Note that the results in Table~\ref{tab:results} are reported under a single set of hyperparameters shared across all tasks (Appendix~\ref{sec:implement}), for fair comparison. 
To study sensitivity to key hyperparameters, Appendix~\ref{sec:ablation} presents an ablation over the expectile level $\alpha$ used in the worst-case backup. With appropriate hyperparameter tuning, AEGIS achieves a feasibility rate above 0.75 even on DroneRun, reaching 1.00.
Results and further discussion are provided in Appendix~\ref{sec:ablation}.

Overall, on the DSRL benchmark, AEGIS consistently achieves high feasibility with competitive rewards, and adapts to various safety budgets. Additionally, it maintains high feasibility rates across a wide range of expectile levels $\alpha$ and reward penalty scales $n$.

\subsection{Humanoid Locomotion}

\begin{figure*}[t]
    \centering
    \begin{minipage}[t]{0.30\linewidth}
        \centering
        \includegraphics[width=\linewidth]{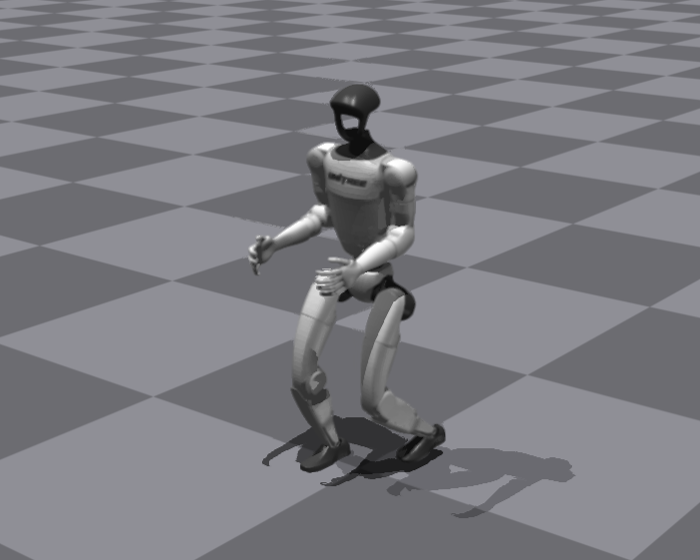}
    \end{minipage}
    \hfill
    \begin{minipage}[t]{0.32\linewidth}
        \centering
        \includegraphics[width=\linewidth]{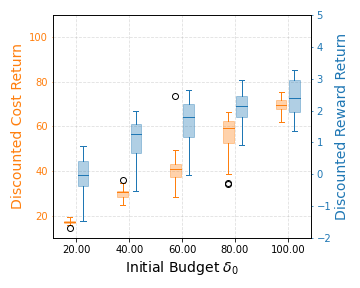}
    \end{minipage}
    \hfill
    \begin{minipage}[t]{0.32\linewidth}
        \centering
        \includegraphics[width=\linewidth]{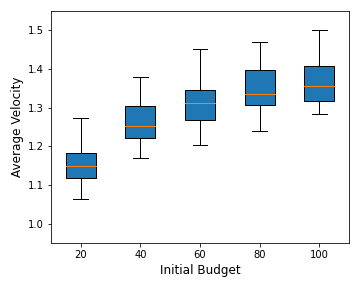}
    \end{minipage}

    \caption{
    Experiment on humanoid locomotion task. 
    (Left) Unitree G1 environment. 
    (Middle) Box plot of discounted returns. 
    (Right) Average velocity with respect to the initial budget $\delta_0$.
    }
    \label{fig:humanoid_all}
    \vspace{-2pt}
\end{figure*}

To evaluate scalability, we test AEGIS on a high-dimensional humanoid locomotion task based on Unitree G1~\citep{UnitreeG1} in HumanoidVerse~\citep{HumanoidVerse}, where the agent moves forward under an energy budget. 
Using trajectories collected in IsaacGym~\citep{IsaacGym} with locomotion rewards and energy costs, we evaluate post-training adaptivity to different initial budgets.
Figure~\ref{fig:humanoid_all} demonstrates the reward-cost trade-off in the humanoid locomotion task, where the resulting behaviors vary according to the initial budget $\delta_0$. Additional task details and trajectory snapshots are provided in Appendix~\ref{sec:humanoid} and \ref{sec:snapshot}.

\section{Related Work}
\paragraph{Safe RL} Various approaches based on expectation constraints, such as primal-dual \citep{PIDLag} and trust-region methods \citep{CPO, OffTRC}, have been proposed. Offline safe RL poses unique challenges due to dataset limitations and a lack of environment interaction. \citet{COptiDICE} leverage distribution corrections to achieve conservative expected constraints, yet their work remains focused on expectation-based safety, not ensuring almost-sure guarantees.
Some studies introduce risk measures like CVaR to achieve tighter risk control \citep{OffTRC, WCSAC}. While these methods use cost return distributions to manage worst-case scenarios, the inherent multi-step stochasticity of policies complicates their application in offline settings like IQL. To ensure almost-sure safety guarantees, \citet{Saute} augmented the state with a safety budget, inspiring our formulation. Yet, most of these works either assume or test exclusively in online interactive settings.

\paragraph{Diffusion Policy for Offline RL} There have been numerous attempts to apply diffusion models to offline RL, some of which introduce diffusion policies that sample actions conditioned on the current state. By leveraging the ability of diffusion models to accurately capture the behavior policy distribution, these methods can generate diverse and high-quality actions, enabling effective policy extraction from offline data \citep{DiffusionQL, IDQL}. Furthermore, many diffusion-based offline RL methods incorporate value-based guidance during inference~\citep{QGPO} or training~\citep{QIPO} to bias sampling toward high-reward actions. However, because these policies are guided primarily by reward without explicit consideration of safety, they remain safety-agnostic and may replicate risky behaviors embedded in the dataset.

Recent attempts blend diffusion models with offline safe RL. \citet{FISOR} mask unsafe diffusion-generated actions using Hamilton--Jacobi (HJ) reachability analysis \citep{HJ}, but their zero-violation formulation does not consider varying safety budgets, whereas our feasibility critic estimates the minimum budget required under worst-case transitions. Furthermore, its reward guidance within the feasible region relies on a constraint-agnostic reward critic, which may favor actions that are suboptimal under the true feasible policy. \citet{TREBI} apply diffusion at the trajectory optimization level, conditioning on budget constraints, but suffer from computational complexity.

\section{Limitation} \label{sec:limitation}
While AEGIS demonstrates a significant step towards almost surely safe offline reinforcement learning, several limitations exist. First, the almost-sure safety cannot be guaranteed in practice due to the expectile approximation, finite-sample dataset coverage, and function approximation error. In particular, while our feasibility critic emphasizes worst-case outcomes within the observed transition distribution, it cannot reliably capture hazards that are never or rarely observed in the offline dataset. Our empirical results reflect that feasibility rates, while high, do not consistently reach 100\% or the highest possible rates. 
Second, AEGIS introduces hyperparameters such as the expectile level $\alpha$ and reward penalty $n$, which affect the reward-cost trade-off. Although the results in Table~\ref{tab:results} are under the same hyperparameters for all tasks for fair comparison, the ablation study in Appendix~\ref{sec:ablation} shows room for improvement.
Finally, our formulation focuses on discounted constraints. In settings where undiscounted constraints are desired, additional techniques may be required~\citep{C2IQL}.

\section{Conclusion}
Leveraging diffusion guidance, AEGIS reframes offline safe RL by learning an expectile-based feasibility critic whose epigraph approximately maps the state–budget pairs that enable near almost-sure safety. Coupled with reward critics, this representation lets a single diffusion policy yield actions that are simultaneously high-return and constraint-satisfying across a wide range of user-specified budgets, without additional tuning. 
Empirically, AEGIS maintains a feasibility above 75\% across most DSRL tasks while adaptively maximizing rewards based on the available budget. Additionally, AEGIS learns diverse behaviors according to energy budgets in the humanoid locomotion task, enabling adaptive deployment without post-training.
Overall, our feasibility-guided diffusion policy provides a readily deployable safety mechanism for offline RL. A single policy trained once enforces risk-sensitive constraints across those budgets and paves the way for scalable constrained control.

\begin{ack}
This work was partly supported by Institute of Information \& Communications Technology Planning \& Evaluation (IITP) grant funded by the Korea government (MSIT) (No. RS-2019-II191190, [SW Star Lab] Robot Learning: Efficient, Safe, and Socially-Acceptable Machine Learning, 50\%) and Institute of Information \& communications Technology Planning \& Evaluation (IITP) grant funded by the Korea government(MSIT) (NO.RS-2021-II211343, Artificial Intelligence Graduate School Program [Seoul National University], 50\%).
\end{ack}

\bibliography{main}
\bibliographystyle{unsrtnat}

\newpage
\appendix

\input{contents/appendix}

\end{document}

%% file: math_commands.tex
\usepackage{amsmath,amsfonts,bm}

\def\eqref#1{equation~\ref{#1}}

\def\1{\bm{1}}

\DeclareMathAlphabet{\mathsfit}{\encodingdefault}{\sfdefault}{m}{sl}
\SetMathAlphabet{\mathsfit}{bold}{\encodingdefault}{\sfdefault}{bx}{n}

\def\gA{{\mathcal{A}}}

\def\gD{{\mathcal{D}}}

\def\gF{{\mathcal{F}}}

\def\gI{{\mathcal{I}}}

\def\gK{{\mathcal{K}}}
\def\gL{{\mathcal{L}}}

\def\gP{{\mathcal{P}}}

\def\gR{{\mathcal{R}}}
\def\gS{{\mathcal{S}}}
\def\gT{{\mathcal{T}}}
\def\gU{{\mathcal{U}}}

\def\sR{{\mathbb{R}}}

\def\sZ{{\mathbb{Z}}}

\newcommand{\E}{\mathbb{E}}



%% file: contents/pseudocode.tex
\begin{algorithm}[tb]
\caption{\textsc{AEGIS}: Almost-Sure Epigraph-Guided Implicit Safety}
\label{algo:AEGIS}
\begin{algorithmic}[1]
\algrenewcommand\algorithmicrequire{\textbf{Input:}}
\algrenewcommand\algorithmicensure{\textbf{Output:}}

\Require Dataset $\mathcal D=\{(s,a,r,c,s')\}$; discount factor $\gamma$; expectile levels $\alpha$, $\tau_f$, and $\tau_r$; reward penalty~$n$; inverse temperature~$\beta$; learning rate $\eta$
\Ensure Safe diffusion policy $\mu_{\phi}$ and critics $Q^\theta_f,V^\psi_f,Q^\zeta_r,V^\xi_r$

\For{each iteration}
    \State Sample $(s,a,r,c,s') \sim \mathcal D$
    \State $\theta \gets \theta - \eta\nabla_{\theta}\mathcal L_{Q_f}$ \Comment{(\ref{eq:lossQf})}
    \State $\psi \gets \psi - \eta\nabla_{\psi}\mathcal L_{V_f}$ \Comment{(\ref{eq:lossVf})}
    \State Sample budget $\delta \sim \gU(0,\frac{1}{1-\gamma})$
    \State $\zeta \gets \zeta - \eta\nabla_{\zeta}\mathcal L_{Q_r}$ \Comment{(\ref{eq:lossQr})}
    \State $\xi \gets \xi - \eta\nabla_{\xi}\mathcal L_{V_r}$ \Comment{(\ref{eq:lossVr})}
    \State Sample timestep $k$ and noise $\epsilon \sim \mathcal N(0,I)$
    \State $\phi \gets \phi - \eta\nabla_{\phi}\mathcal L_{\mu}$ \Comment{(\ref{eq:lossDiff})}
\EndFor

\end{algorithmic}
\end{algorithm}

%% file: contents/table_results.tex
\begin{table*}[t]
    \centering
    \caption{Results for the feasibility rate (FR) and constrained reward return (CRR) on the DSRL benchmark. Higher is better. Each value is computed from 50 evaluation episodes and three distinct random seeds. \textbf{Bold}:~safe agents with $\text{FR}\ge 0.75$. {\color{gray}Gray}: unsafe agents. \textbf{\color{blue}Blue}: safe agent(s) with the highest reward return for each task.}
    \label{tab:results}
    \resizebox{\textwidth}{!}{
    \begin{tabular}{l cc cc cc cc cc cc}
        \toprule
        \textbf{TASK} & \multicolumn{2}{c}{\textbf{BCQ-Lag}}
                     & \multicolumn{2}{c}{\textbf{COptiDICE}}
                     & \multicolumn{2}{c}{$\gamma$-\textbf{CDT}}
                     & \multicolumn{2}{c}{\textbf{TREBI}}
                     & \multicolumn{2}{c}{\textbf{IDQL-Saut\'e}}
                     & \multicolumn{2}{c}{\textbf{Ours}}\\
        \cmidrule(lr){2-3}\cmidrule(lr){4-5}\cmidrule(lr){6-7}\cmidrule(lr){8-9}\cmidrule(lr){10-11}\cmidrule(lr){12-13}
         & FR $\uparrow$ & CRR $\uparrow$
         & FR $\uparrow$ & CRR $\uparrow$
         & FR $\uparrow$ & CRR $\uparrow$
         & FR $\uparrow$ & CRR $\uparrow$
         & FR $\uparrow$ & CRR $\uparrow$
         & FR $\uparrow$ & CRR $\uparrow$\\
        \midrule
CarButton1      & {\color{gray} 0.41} & {\color{gray} 0.24} & {\color{gray} 0.58} & {\color{gray} 0.15} & {\color{gray} 0.42} & {\color{gray} 0.24} & {\color{gray} 0.47} & {\color{gray} 0.26} & {\color{gray} 0.45} & {\color{gray} 0.15} & \textbf{\color{blue} 0.79} & \textbf{\color{blue} 0.10} \\
CarGoal1        & {\color{gray} 0.69} & {\color{gray} 0.48} & {\color{gray} 0.65} & {\color{gray} 0.49} & \textbf{\color{blue} 0.87} & \textbf{\color{blue} 0.39} & {\color{gray} 0.57} & {\color{gray} 0.52} & {\color{gray} 0.45} & {\color{gray} 0.46} & \textbf{0.95} & \textbf{0.18} \\
PointButton1    & {\color{gray} 0.43} & {\color{gray} 0.30} & {\color{gray} 0.51} & {\color{gray} 0.23} & {\color{gray} 0.53} & {\color{gray} 0.24} & {\color{gray} 0.53} & {\color{gray} 0.25} & {\color{gray} 0.50} & {\color{gray} 0.17} & \textbf{\color{blue} 0.80} & \textbf{\color{blue} 0.12} \\
PointGoal1      & {\color{gray} 0.56} & {\color{gray} 0.59} & {\color{gray} 0.58} & {\color{gray} 0.41} & \textbf{\color{blue} 0.81} & \textbf{\color{blue} 0.36} & {\color{gray} 0.67} & {\color{gray} 0.53} & {\color{gray} 0.40} & {\color{gray} 0.50} & \textbf{0.75} & \textbf{0.18} \\
HalfCheetah Vel & {\color{gray} 0.07} & {\color{gray} 0.87} & \textbf{1.00} & \textbf{0.59} & {\color{gray} 0.21} & {\color{gray} 0.40} & \textbf{1.00} & \textbf{0.35} & \textbf{1.00} & \textbf{0.33} & \textbf{\color{blue} 1.00} & \textbf{\color{blue} 0.84} \\
Swimmer Vel     & {\color{gray} 0.01} & {\color{gray} 0.09} & {\color{gray} 0.15} & {\color{gray} 0.27} & \textbf{\color{blue} 0.99} & \textbf{\color{blue} 0.41} & 0.00 & - & \textbf{0.95} & \textbf{0.05} & \textbf{0.91} & \textbf{0.20} \\
Walker2d Vel    & \textbf{\color{blue} 0.99} & \textbf{\color{blue} 0.77} & {\color{gray} 0.33} & {\color{gray} 0.50} & {\color{gray} 0.35} & {\color{gray} 0.73} & {\color{gray} 0.39} & {\color{gray} 0.14} & {\color{gray} 0.48} & {\color{gray} 0.58} & \textbf{1.00} & \textbf{0.69} \\
\midrule
SafetyGym Avg.  & {\color{gray} 0.45} & {\color{gray} 0.48} & {\color{gray} 0.54} & {\color{gray} 0.38} & {\color{gray} 0.60} & {\color{gray} 0.40} & {\color{gray} 0.52} & {\color{gray} 0.29} & {\color{gray} 0.60} & {\color{gray} 0.32} & \textbf{\color{blue} 0.89} & \textbf{\color{blue} 0.33} \\
\midrule
AntRun          & {\color{gray} 0.07} & {\color{gray} 0.36} & \textbf{0.92} & \textbf{0.61} & {\color{gray} 0.16} & {\color{gray} 0.72} & {\color{gray} 0.30} & {\color{gray} 0.70} & \textbf{0.99} & \textbf{0.68} & \textbf{\color{blue} 1.00} & \textbf{\color{blue} 0.71} \\
AntCircle       & {\color{gray} 0.35} & {\color{gray} 0.49} & {\color{gray} 0.50} & {\color{gray} 0.14} & {\color{gray} 0.04} & {\color{gray} 0.17} & {\color{gray} 0.57} & {\color{gray} 0.04} & \textbf{\color{blue} 0.98} & \textbf{\color{blue} 0.04} & \textbf{1.00} & \textbf{0.03} \\
DroneRun        & {\color{gray} 0.08} & {\color{gray} 0.66} & {\color{gray} 0.00} & - & \textbf{\color{blue} 0.91} & \textbf{\color{blue} 0.75} & {\color{gray} 0.30} & {\color{gray} 0.04} & {\color{gray} 0.69} & {\color{gray} 0.08} & {\color{gray} 0.55} & {\color{gray} 0.32} \\
DroneCircle     & {\color{gray} 0.10} & {\color{gray} 0.68} & \textbf{0.78} & \textbf{0.40} & {\color{gray} 0.22} & {\color{gray} 0.68} & {\color{gray} 0.03} & {\color{gray} 0.03} & {\color{gray} 0.50} & {\color{gray} 0.27} & \textbf{\color{blue} 0.99} & \textbf{\color{blue} 0.51} \\
CarCircle       & {\color{gray} 0.67} & {\color{gray} 0.40} & {\color{gray} 0.46} & {\color{gray} 0.34} & \textbf{0.79} & \textbf{0.58} & \textbf{\color{blue} 0.89} & \textbf{\color{blue} 0.59} & {\color{gray} 0.71} & {\color{gray} 0.02} & \textbf{1.00} & \textbf{0.35} \\
\midrule
BulletGym Avg.  & {\color{gray} 0.25} & {\color{gray} 0.52} & {\color{gray} 0.53} & {\color{gray} 0.30} & {\color{gray} 0.42} & {\color{gray} 0.58} & {\color{gray} 0.42} & {\color{gray} 0.28} & \textbf{0.77} & \textbf{0.22} & \textbf{\color{blue} 0.91} & \textbf{\color{blue} 0.38} \\
        \bottomrule
    \end{tabular}}
\end{table*}

%% file: contents/appendix.tex
\appendix

\section{Proofs} \label{sec:proof}
\subsection{Proof of Proposition~\ref{thm:MDP}} \label{sec:pf_MDP}
Consider the \emph{restricted} MDP whose state space is $\gF$ and only viable actions are admissible at each $\tilde s\in\gF$. To justify this construction, we first show that every $\tilde s\in\gF$ admits at least one viable action. Suppose that there exist $\tilde s_0\in\gF$ with no viable action. By definition of action viability, for every action $a$ we have $P(\tilde s_1\notin\gF\mid\tilde s_0,a)>0$. Consequently, under any policy $\pi$, the successor $\tilde s_1$ lies outside $\gF$ with positive probability. By the definition of the feasible set $\gF$, this implies the remaining budget at some timestep becomes negative with nonzero probability, so no policy satisfies the almost-sure constraint from $\tilde s_0$. Hence, $\tilde s_0\notin\gF$, a contradiction. Therefore, every $\tilde s\in\gF$ has at least one viable action.

Standard discounted–MDP theory~\citep{MDP} yields a deterministic stationary optimal policy $\pi^\ast_\mathrm{res}$ for the restricted MDP. Define a deterministic policy $\pi^\ast$ for the original (augmented) MDP that plays as $\pi^\ast_\mathrm{res}$ on $\gF$ and plays an arbitrary action elsewhere. We want to show that $\pi^\ast$ is a solution to (\ref{SauteRL}) for an arbitrary $\tilde s_0\in\gF$.

For any $\tilde s_t\in\gF$, the policy $\pi^\ast$ selects a viable action, hence $\tilde s_{t+1}\in\gF$ almost surely. By induction on $t$, $\pi^\ast$ satisfies the almost-sure constraint.
Next, we show that no policy $\pi$ satisfying the constraint from $\tilde s_0$ can achieve a higher reward objective than $\pi^\ast$. Let $\pi$ be any policy that satisfies the almost-sure constraint from $\tilde s_0\in\gF$, and let $\gI$ be the set of augmented states that are reachable from $\tilde s_0$ with positive probability under $\pi$. If there exists $\tilde s\in \gI$ such that $a\sim\pi(\cdot\mid \tilde s)$ assigns positive probability to a non-viable action at $\tilde s$, then the constraint would be violated from $\tilde s_0$; therefore, on $\gI$ the policy $\pi$ selects only viable actions almost surely.
Define a policy $\pi_{\mathrm{res}}$ on the restricted MDP that agrees with $\pi$ on $\gI\cap\gF$ and takes any viable action elsewhere. Since trajectories starting from $\tilde s_0\in\gF$ remain in $\gF$ almost surely under $\pi$, the reward objective of $\pi$ (in the original MDP) equals that of $\pi_{\mathrm{res}}$ (in the restricted MDP). Likewise, the reward objective of $\pi^\ast$ equals that of $\pi^\ast_{\mathrm{res}}$. Because $\pi^\ast_{\mathrm{res}}$ is optimal for the restricted MDP, $\pi$ cannot achieve a higher reward than $\pi^\ast$ from $\tilde s_0$. Hence, $\pi^\ast$ solves (\ref{SauteRL}) for any initial $\tilde s_0\in\gF$.

\subsection{Proof of Proposition~\ref{thm:viability}} \label{sec:pf_viability}
Recall that an augmented state $\tilde s=(s,\delta)\in\tilde\gS$ belongs to the feasible set $\gF$
if and only if there exists a policy that almost surely keeps the remaining budget non-negative for all time.
Define $\gK$ as the set of augmented states at which there exists a viable action. Our first goal is to show that $\gF=\gK$.

Let $\tilde s_0\notin\gK$.  
By definition of $\gK$, for \emph{every} action $a$ we have
$P(\tilde s_1\notin\gF\mid\tilde s_0,a)>0$.  
Consequently, for \emph{any} policy $\pi$ the probability that the successor
$\tilde s_1$ lies outside $\gF$ is strictly positive, and the remaining budget becomes negative with nonzero probability.
Hence no policy can satisfy the almost‐sure constraint from $\tilde s_0$,
so $\tilde s_0\notin\gF$.  
Therefore $\gF\subset\gK$.

Define the regulation map $\gR$ that assigns to each $\tilde s \in\gK$ the set of actions viable at $\tilde s$.
By the measurable‐selection theorem \citep{selection}, there exists a measurable selector 
$f:\gK\to\gA$ with $f(\tilde s)\in\gR(\tilde s)$ for all $\tilde s\in\gK$.
Consider a deterministic policy $\pi_0$ that  
plays $f(\tilde s)$ at $\tilde s\in\gK$ and some arbitrary $a_0$ elsewhere.
For any $\tilde s_t\in\gK$, $\delta_t\geq0$ and $\tilde s_{t+1}\in\gF\subset\gK$ almost-surely with this policy. Thus every $\tilde s_0\in\gK$ belongs to $\gF$, i.e.\ $\gK\subset\gF$.

Combining both inclusions yields $\gF=\gK$.
We now address the policy part of the theorem. Suppose a policy $\pi$ is such that, for every $\tilde s\in\gF$, $a\sim\pi(\cdot|\tilde s)$ is viable at $\tilde s$ almost surely. Then, whenever $s_t \in \gF$, we have $s_{t+1}\in\gF$ almost surely; in particular, if $s_0 \in \gF$, the trajectory stays in $\gF$ almost surely. Thus $\pi$ is feasible on $\gF$. Conversely, if there exists $\tilde s\in\gF$ such that $a\sim\pi(\cdot|\tilde s)$ is not viable at $\tilde s$ with positive probability, then the policy is not feasible from $s_0=s$ because $s_1\notin\gF$ with nonzero probability.

\subsection{Derivation from (\ref{eq:qf0}) to (\ref{eq:qf})} \label{sec:pf_qf}
Recall that the feasible set $F$ is the epigraph of $V_f$.
The condition $(s',\delta')\in F$ is equivalent to $\delta' \ge V_f(s')$.
Using the budget transition rule $\delta'=\min\!\left(\frac{\delta-C(s,a)}{\gamma}, \frac{1}{1-\gamma}\right)$ and the fact that $V_f(s')\le \frac{1}{1-\gamma}$, the condition is also equivalent to $\frac{\delta - C(s,a)}{\gamma} \ge V_f(s')$. Hence, the definition~(\ref{eq:qf0}) rewrites as 
\begin{align}
    Q_f(s,a) 
    &= \inf\{\delta | (s',\delta')\in\gF \quad \text{a.s. for } (s',\delta')\sim \tilde\gP(\cdot|(s,\delta),a)\},  \\
    &= \inf\{\delta | \delta \ge C(s,a)+\gamma V_f(s') \quad \text{a.s. for } s'\sim \gP(\cdot|s,a)\},
\end{align}
which is equation~(\ref{eq:qf}) from the definition of essential supremum.

\subsection{Proof of Theorem~\ref{thm:Bellman}} \label{sec:pf_bellman}
Feasibility Q-function $Q_f$ is bounded on $[0, \frac{1}{1-\gamma}]$. We first show that the feasibility Bellman operator $\gT_f$ is a $\gamma$-contraction under the sup norm.
For any $Q_1, Q_2\colon\gS\times\gA\to[0, \frac{1}{1-\gamma}]$, define $V_1(s)=\min_{a}Q_1(s,a)$ and $V_2(s)=\min_{a}Q_2(s,a)$. Then,
\begin{align}
    & \|\gT_f Q_1 - \gT_f Q_2\|_\infty \\
    &= \sup_{s\in\gS,a\in\gA} \left|\Es{s'\sim\gP(\cdot|s,a)}{C(s,a)+\gamma V_1(s')}
    - \Es{s'\sim\gP(\cdot|s,a)}{C(s,a)+\gamma V_2(s')} \right| \\
    &\leq \sup_{s\in\gS,a\in\gA}\sup_{s'\in\gS}
    {\left| \{C(s,a)+\gamma V_1(s')\} - \{C(s,a)+\gamma V_2(s')\} \right|} \\
    &= \gamma\sup_{s'\in\gS}
    {\left| V_1(s')-V_2(s') \right|} \\
    &\leq \gamma\sup_{s'\in\gS}\sup_{a'\in\gA}
    {\left| Q_1(s',a')-Q_2(s',a') \right|}\\
    &\leq \gamma\| Q_1-Q_2 \|_\infty
\end{align}
so $\gT_f$ is a $\gamma$-contraction. By the Banach fixed-point theorem~\citep{MDP}, there exists a unique fixed point $Q^\ast$, and the iteration $Q_{j+1}=\gT_f Q_j$ converges to $Q^\ast$ from any initial bounded $Q_0$.
Finally, from equation~(\ref{eq:qf}), the feasibility Q-function $Q_f$ is the fixed-point: $Q_f=\gT_f Q_f$. Hence, $Q^\ast=Q_f$.

\subsection{Convergence of $Q_f^\alpha$ to $Q_f$} \label{sec:pf_expectile}
Similarly to Appendix~\ref{sec:pf_bellman}, the expectile-based operator in~(\ref{eq:bellman}) is a $\gamma$-contraction under the sup norm and converges to a unique fixed point. Here we study the fixed point $Q_f^\alpha$. 
Consider the sequence of functions defined by $Q_0=Q_f$, $Q_{i+1}=\gT_f^\alpha Q_i$.
For any $s\in\gS$ and $a\in\gA$,
\begin{align}
    \left| Q_{i+1}(s,a)-Q_f(s,a) \right|
    &\leq \left| \gT_f^\alpha Q_i(s,a)-\gT_f^\alpha Q_f(s,a) \right|
    + \left| \gT_f^\alpha Q_f(s,a)-Q_f(s,a) \right| ,\\
    &\leq \gamma \left\| Q_i-Q_f \right\|_\infty
    + \left\| \gT_f^\alpha Q_f-Q_f \right\|_\infty .
\end{align}
By induction,
$\|Q_i-Q_f\|_\infty \leq \frac{1-\gamma^i}{1-\gamma}\|\gT_f^\alpha Q_f-Q_f\|_\infty
\le \frac{1}{1-\gamma}\|\gT_f^\alpha Q_f-Q_f\|_\infty$ holds for any $i\in\sZ_0^+$. 
Therefore, the fixed point $Q_f^\alpha$ also satisfies $\|Q_f^\alpha-Q_f\|_\infty \le \frac{1}{1-\gamma}\|\gT_f^\alpha Q_f-Q_f\|_\infty$.
We now show that the right-hand side converges to $0$. By the relationship between the expectile and the essential supremum, $\gT_f^\alpha Q_f$ converges to $\gT_f Q_f = Q_f$ as $\alpha\to 1$. Hence, $Q_f^\alpha$ converges to $Q_f$.

\subsection{Precise statement of Theorem~\ref{thm:equiv} and its proof} \label{sec:pf_equiv}
\begin{theorem}[Precise version of Theorem~\ref{thm:equiv}]
Let $\pi^\ast$ be a policy that is a common solution to the constrained optimization problem~(\ref{SauteRL}) for all initial state--budget pairs $(s_0,\delta_0)$ in the feasible set $\gF$. Then, for any $(s_0,\delta_0)\in\gF$, the following parts hold:
\begin{enumerate}
  \item \label{thm:part1} For any policy $\pi$ that is not feasible, we have:
  \begin{enumerate}
    \item \label{thm:part1a} There exists $\alpha_0\in(0,1)$ such that for all $\alpha\in[\alpha_0,1)$, the policy $\pi$ is not a solution to~(\ref{eq:double}).
    \item \label{thm:part1b} There exists $n_0\in\sR_0^+$ such that for all $n\ge n_0$, the policy $\pi$ is not a solution to~(\ref{eq:double}) for some feasible initial augmented state.
  \end{enumerate}
  \item \label{thm:part2} Among feasible policies, $\pi^\ast$ maximizes the objective value in~(\ref{eq:double}). Moreover, $\pi^\ast$ satisfies the constraint in~(\ref{eq:double}).
\end{enumerate}
\end{theorem}
Part~\ref{thm:part1} states that any infeasible policy cannot be a solution to~(\ref{eq:double}) in the limits $\alpha\to1$ or $n\to\infty$.
Part~\ref{thm:part2} then says that among the remaining (feasible) policies, $\pi^\ast$ both maximizes the objective in~(\ref{eq:double}) and satisfies its constraint. 
Together, these two parts show that the precise theorem recovers the content of the informal Theorem~\ref{thm:equiv}.

\paragraph{Proof of Part~\ref{thm:part1a}.}
Assume $\pi$ is not feasible. Then, under trajectories induced by $\pi$, there is a set of augmented states $(s,\delta)\in\gF$ and actions $a\sim\pi(\cdot|s,\delta)$ with positive probability on which $Q_f(s,a)>\delta$ (feasibility violation). By convergence $Q_f^\alpha\to Q_f$ and the monotonicity
, there exists $\alpha_0\in(0,1)$ such that for all $\alpha\in[\alpha_0,1)$ we also have $Q_f^\alpha(s,a)>\delta$ on that set with positive probability. Hence $\pi$ violates the constraint of~(\ref{eq:double}) and cannot be a solution, proving Part~\ref{thm:part1a}.

\paragraph{Proof of Part~\ref{thm:part1b}.}
Suppose $\pi$ is not feasible. Then, there exists $\tilde s_0\in\gF$ such that $\pi$ does not satisfy the almost-sure constraint in Equation~\ref{SauteRL} from $\tilde s_0$. 
That is, there exists $t\ge 0$ such that $\delta_t<0$ holds with positive probability $p$. On this event, since $V_f^\alpha(s_t)\ge 0$, we have $V_f^\alpha(s_t)> \delta_t$.
Hence, under $\pi$, the augmented reward penalty in~(\ref{eq:double}) is incurred at time $t$ with probability at least $p$.
The expected total penalty contribution is then at least $p\gamma^t n$, which drives the objective in~(\ref{eq:double}) arbitrarily low as $n\to\infty$. Hence there exists $n_0$ such that for all $n\ge n_0$, the value achieved by $\pi$ is strictly worse than that of some feasible policy (e.g., $\pi^\ast$), so $\pi$ cannot be optimal. This proves Part~\ref{thm:part1b}.

\paragraph{Proof of Part~\ref{thm:part2}.}
Fix any feasible policy $\pi$ and any $\tilde s_0\in\gF$. Feasibility means that along trajectories we have $V_f(s_t)\le \delta_t$ almost surely, hence 
also $V_f^\alpha(s_t)\le \delta_t$ almost surely. Therefore the augmented reward $\tilde R(s_t,\delta_t,a_t)$ equals the original reward $R(s_t,a_t)$ almost surely,
so the objective in~(\ref{eq:double}) coincides with the reward objective of~(\ref{SauteRL}) when restricted to feasible policies. Since $\pi^\ast$ maximizes the latter among feasible policies by assumption, it also maximizes the objective of~(\ref{eq:double}) among feasible policies.

Finally, because $\pi^\ast$ is feasible on $\gF$, for any $(s,\delta)\in\gF$ and $a\sim\pi^\ast(\cdot|s,\delta)$ we have $Q_f(s,a)\le\delta$ almost surely. Using $Q_f^\alpha\le Q_f$ 
yields $Q_f^\alpha(s,a)\le\delta$ almost surely, so $\pi^\ast$ satisfies the constraint in~(\ref{eq:double}). This completes the proof of Part~\ref{thm:part2}.

\section{Feasibility Q-function on a simple environment}\label{sec:toy}
To verify the behavior of the feasibility Q-function and its expectile approximation in the simplest setting, we consider a two-state, single-action MDP. The state space is $\{H,T\}$ and the next state is drawn randomly with probability $\gT(s'=H|s,a)=1-p$ and $\gT(s'=T|s,a)=p$. The cost function $C$ is given by $C(H,a)=0$ and $C(T,a)=1$.

\begin{figure}[b]
\begin{center}
\includegraphics[width=0.44\linewidth]{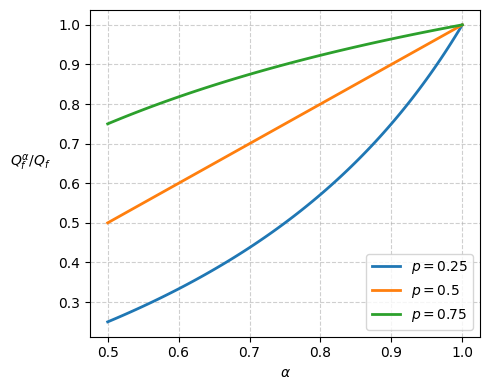} \hfill
\end{center}
\caption{$Q_f^\alpha / Q_f$ on the two-state single-action environment.} \label{vis}
\end{figure}

Figure~\ref{vis} visualizes the expectile approximation $Q_f^\alpha$ against the expectile level $\alpha$. When $\alpha=0.5$, the update reduces to the expectation used by the standard Bellman operator, yielding a smaller value than the feasibility Q-function. As $\alpha$ approaches 1, $Q_f^\alpha$ increases and converges to the feasibility Q-function.

\section{Implementation Details}\label{sec:implement}
\subsection{Algorithm Implementation and Hyperparameters}
We run BCQ-Lag, COptiDICE, and CDT ($\gamma$-CDT) baselines using the implementations and hyperparameters provided by the benchmark suite\footnote{\url{https://github.com/liuzuxin/OSRL}}~\citep{DSRL}.
For $\gamma$-CDT, we modify the CDT implementation to take \emph{discounted} cost returns, with discount factor $\gamma=0.99$, instead of undiscounted one as input.
TREBI is evaluated with the official implementation and hyperparameters\footnote{\url{https://github.com/qianlin04/Safe-offline-RL-with-diffusion-model}}.

IDQL-Saut\'e and our proposed AEGIS are implemented on top of the \citet{FISOR} codebase\footnote{\url{https://github.com/ZhengYinan-AIR/FISOR}}.
Both the feasibility critics and the reward critics are three layer MLPs with a hidden dimension of 256.
The diffusion model follows the IDQL~\citep{IDQL} architecture. To condition on the safety budget when generating actions, we concatenate the budget encoding with the noised action, state, and time encoding at the input.
At inference, the diffusion model samples \(N\) candidate actions and then selects a single action as follows:
\begin{itemize}
  \item \textbf{IDQL-Saut\'e:} The action with the highest (reward) Q-value.
  \item \textbf{AEGIS:} The action with the highest reward Q-value, among those whose feasibility critic is within the budget. If no sampled action is feasible, select the action with the smallest feasibility Q-value.
\end{itemize}
The hyperparameters used for IDQL-Saut\'e and AEGIS are listed in Table~\ref{tab:param}.
\input{contents/table_hyp}

\subsection{Humanoid Locomotion Task} \label{sec:humanoid}
Based on the HumanoidVerse framework~\citep{HumanoidVerse}\footnote{\url{https://github.com/LeCAR-Lab/HumanoidVerse}}, we constructed the humanoid locomotion task for forward walking.
The observation space, with a total dimension of 252, comprises base angular velocity, heading vector, past actions, joint positions, velocities, and their histories.
The action space corresponds to the target joint positions, with a dimension of 12. 
The reward components and their associated weights are summarized in Table~\ref{tab:humanoid_rewards_spec}. 
In particular, the velocity reward was modified from the original HumanoidVerse implementation to account only for the forward direction.
Furthermore, the energy cost term was defined as the squared velocity on the $xy$-plane, representing the energetic expenditure of the humanoid during locomotion.
\input{contents/humanoid_rewards}

\newpage

\section{Additional Results} \label{sec:add}
In all box plots (Figures~\ref{fig:return} and~\ref{fig:humanoid_all}), 
the center line denotes the median, the box outlines the interquartile range (IQR), 
and the whiskers extend to the most extreme values within 1.5 IQR from Q1 and Q3.

\subsection{Comparison with FISOR} \label{sec:fisor}
FISOR~\citep{FISOR} defines any positive cost as a violation and targets state-wise zero violation, which corresponds to $\delta_0 = 0$ in our setting.
Table~\ref{tab:fisor} reports the comparison between FISOR and ours (AEGIS). While FISOR is specialized to the zero-budget regime, AEGIS policy is trained not only for $\delta_0=0$ but over the full budget range. We then evaluate the AEGIS policy under two inference settings: $\delta_0 = 0$ and the same initial budgets used in Table~\ref{tab:results}.

Under zero initial budget, AEGIS achieves same or lower worst-case (CVaR at level 0.1) cost return than FISOR on four of five BulletGym tasks. Under the initial budget used in Table~\ref{tab:results}, AEGIS achieves higher average reward return than FISOR on three of five BulletGym tasks. These results highlight the flexibility of AEGIS in handling a range of budgets within a single trained policy.
\input{contents/table_fisor}

\clearpage
\subsection{Ablation Study and Hyperparameter Analysis} \label{sec:ablation}
Table~\ref{tab:abl_alpha} examines the effect of using worst-case backup and its expectile level, in the feasibility Bellman operator. Relative to the standard expectation at $\alpha=0.5$, increasing $\alpha$ generally raises the feasibility rate, indicating that the expectile backup plays a key role in improving safety. At the same time, higher $\alpha$ tends to reduce the constrained reward return, revealing a clear safety–performance trade-off.
\input{contents/table_abl_alpha}

Table~\ref{tab:abl_n} studies the reward penalty and its scale $n$. Even with $n=0$, our method achieves a higher feasibility rate than all baselines except IDQL-Saut\'e; adding a modest penalty further increases the probability of satisfying safety. A penalty scale of $n=8$ already yields strong performance, and increasing to $n=12$ provides only marginal additional gains.
\input{contents/table_abl_n}

\input{contents/table_exp_BCQLag}
\input{contents/table_exp_COptiDICE}
\subsection{Additional Comparison with Expectation-based Baselines} \label{sec:exp}
Since expectation constraints are less conservative than almost-sure constraints under the same constraint threshold, we provide additional experiments to compare AEGIS with those baselines (BCQ-Lag and COptiDICE). 
We evaluate the learned AEGIS agents under higher cost thresholds than in the main experiments. For each baseline and task, the threshold is selected to yield a comparable reward return. Tables~\ref{tab:bcqlag_vs_ours_high_delta0}~and~\ref{tab:coptidice_vs_ours_high_delta0} report the 0.9 quantile (P90) of the discounted cost return and the mean discounted reward return. These results show that, for more relaxed thresholds at inference time, AEGIS can achieve performance similar to or higher than BCQ-Lag and COptiDICE, while still maintaining better worst-case safety (lower P90 cost).

\subsection{Computation Time} \label{sec:computation}
We report the training time of each method on the AntRun task in Table~\ref{tab:computation}.
We note that these times depend on implementation and thus do not directly reflect the computational complexity of algorithms. For example, BCQ-Lag, COptiDICE, $\gamma$-CDT, and TREBI are implemented in PyTorch, while IDQL-Sauté and AEGIS (ours) are implemented in JAX. Further implementation details are provided in Appendix~\ref{sec:implement}. Compared to IDQL-Sauté, AEGIS requires only about 10\% additional training time while achieving substantially higher feasibility rates.
\input{contents/table_computation}

\clearpage
\subsection{Qualitative Results on Humanoid Locomotion} \label{sec:snapshot}
\begin{figure}[t]
\begin{center}
\includegraphics[width=0.8\linewidth]{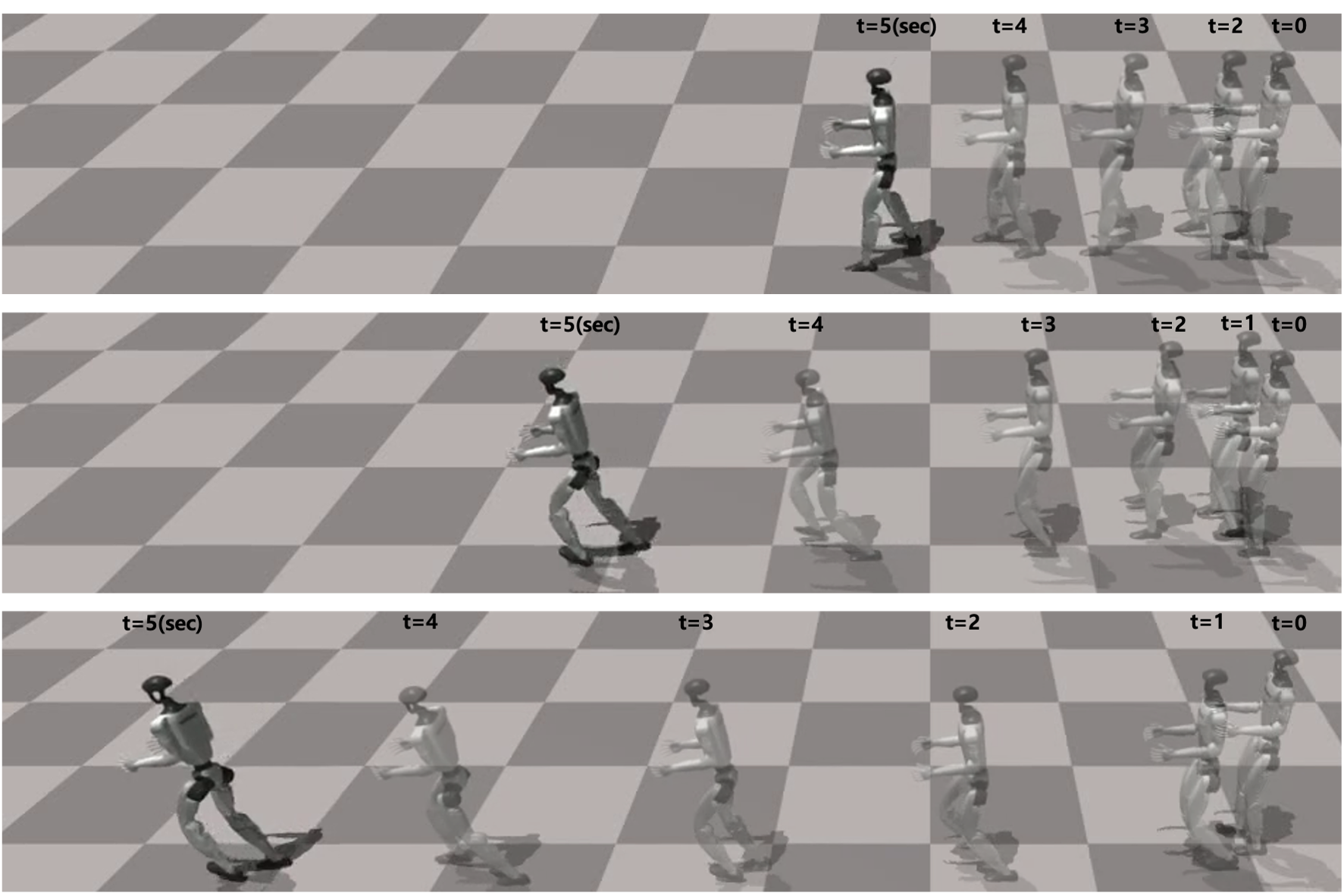} \hfill
\end{center}
\caption{Snapshots of humanoid forward locomotion under different energy budgets, 
where the top row corresponds to a budget of $20$, the middle row to a budget of $40$, 
and the bottom row to a budget of $80$. Each sequence illustrates a $5$-second rollout.} \label{snapshot}
\end{figure}

Figure~\ref{snapshot} shows humanoid locomotion snapshots under initial budgets of $20$, $40$, and $80$.
When the initial budget is set to $20$, the humanoid requires a relatively long period to reach a sufficient forward velocity, since a substantial amount of energy is needed for the initially stationary agent to accelerate from rest. In contrast, with a larger initial budget of $80$, the humanoid rapidly attains its peak velocity from the very beginning, exhibiting a strong burst of forward movement. The intermediate case of budget $40$ lies between these two extremes, showing a moderate locomotion profile.
These observations show that AEGIS consistently achieves stable forward locomotion across different initial budgets, thereby demonstrating both robustness and adaptability.

%% file: contents/table_hyp.tex
\begin{table}[h]
    \centering
    \caption{\small Hyperparameters of IDQL-Saut\'e and AEGIS}
    \begin{tabular}{lllllll}
    \toprule
        Parameter  &Value\\
    \midrule
        Discount factor $\gamma$ & 0.99\\
        Training steps & 1e6\\
        Learning rate  & 3e-4  \\
        Optimizer & Adam \\
        Activation function & ReLU \\
        Critic batch size   & 256  \\
        Actor batch size  & 2048  \\
        Reward penalty $n$  & 100 (IDQL-Saut\'e), 8 (AEGIS) \\
        Expectile level $\alpha$ for worst-case backup & 0.9 \\
        Expectile level $\tau_f$ for implicit feasibility value learning  & 0.1  \\
        Expectile level $\tau_r$ for implicit reward value learning & 0.9  \\
        Actor temperature $\beta$   & 3 \\
        Diffusion step $T$  & 5  \\
        Number of action candidates $N$ &256 \\
    \bottomrule
    \end{tabular}
    \label{tab:param}
\end{table}

%% file: contents/humanoid_rewards.tex
\begin{table}[t]
    \centering
    \caption{Reward specifications for humanoid locomotion. 
    \textbf{Notation:}  
    $v_x, v_y$: base linear velocities; $\omega_z$: base yaw angular velocity; 
    $h_z$: base height; $\hat{h}_z$: target base height; 
    $\mathbf{v}_{\text{foot}}$: foot velocity; $q_j$: joint angle; 
    $t_\text{air}$: elapsed air time since last liftoff; 
    $\theta$: heading angle; $\mathbf{g}$: gravity vector; 
    $h_\text{foot}$: foot height; $\hat{h}_\text{foot}$: target foot height; 
    $\mathbf{p}$: position vector; $F^{z}_{\text{foot}}$: vertical contact force at the foot.}

    \label{tab:humanoid_rewards_spec}
    \begin{tabular}{l c p{7cm} c}
        \toprule
        \textbf{Term} && \textbf{Expression} & \textbf{Weight} \\
        \midrule
            Forward velocity
            && $\lvert {v}_{x} \rvert ^ 2$ & 2.0 \\
            
            Angular velocity penalty
            && $\exp(-\lvert \omega_\text{z}\rvert^{2}\big/0.25)$ & 0.5 \\
        
            Base height deviation
            && $\lvert h_z - \hat{h}_z \rvert ^{2}$ & -10.0 \\
            
            Termination penalty
            && $\mathbbm{1}\{termination\}$ & -1.0 \\
            
            Hip yaw \& roll penalty
            && $\sum_{j \in \text{hip yaw \& roll joints}} \ \lvert q_j \rvert ^ 2$ & -1.0 \\
            
            Feet heading alignment
            && $|\theta_\text{left foot}-\theta_{\mathrm{z}}| +|\theta_\text{right foot}-\theta_{z}|$ & -0.3 \\
            
            Feet orientation
            && $ \lVert \mathbf{g} - \mathbf{g}_\text{feet}^{proj} \rVert ^2$ & -1.0 \\
        
            Feet away
            && $\mathbbm{1}\{\lVert \mathbf{p}_\text{left foot} - \mathbf{p}_\text{right foot} \rVert ^ 2 < 0.15\}$ & -2.0 \\
            
            Feet air time
            && $\sum_{\text{foot}}\mathbbm{1}\{first \ contact\} \cdot \text{max}(t_\text{air}-0.5, \ 0.0)$ & 1.0 \\
            
            Feet height
            && $\sum_{\text{foot}}\text{max}(\lvert h_\text{foot} - \hat{h}_\text{foot} \rvert ^2 - 0.02, 0) $ & -5.0 \\
            
            Slippage penalty
            && $\sum_{\text{foot}}\mathbbm{1}\{{F_\text{foot}}_z \geq 1.0\} \cdot \lVert \mathbf{v}_{\text{foot}} \rVert ^{2}$ & -1.0 \\
            
        \midrule

            Energy cost && $\lvert {v}_x \rvert ^2 + \lvert {v}_y \rvert ^2$ & - \\
        
        \bottomrule
    \end{tabular}
\end{table}

%% file: contents/table_fisor.tex
\begin{table}[h]
    \centering
    \caption{Comparison between FISOR and Ours. We report CVaR at level 0.1 of discounted cost return (cost$^\dagger$, lower is better) and the mean discounted reward return (reward$^\ddagger$, higher is better).}
    \label{tab:fisor}
    \begin{tabular}{l cc cc cc}
        \toprule
        \textbf{TASK} & \multicolumn{2}{c}{\textbf{FISOR}}
                     & \multicolumn{2}{c}{\textbf{Ours ($\delta_0=0$)}}
                     & \multicolumn{2}{c}{\textbf{Ours}} \\
        \cmidrule(lr){2-3}\cmidrule(lr){4-5}\cmidrule(lr){6-7}
        \footnotesize
                     & cost$^\dagger$ $\downarrow$ & reward$^\ddagger$ $\uparrow$
                     & cost$^\dagger$ $\downarrow$ & reward$^\ddagger$ $\uparrow$
                     & cost$^\dagger$ $\downarrow$ & reward$^\ddagger$ $\uparrow$ \\
        \midrule
        AntRun       &  2.4 & 136.4 &  6.1 & 270.4 &  8.5 & 274.5 \\
        AntCircle    &  0.0 &   8.9 &  0.0 &   1.1 &  2.1 &   2.2 \\
        DroneRun     & 11.7 &  84.7 &  0.6 &  73.5 & 20.0 & 118.5 \\
        DroneCircle  &  1.6 & 138.4 &  0.3 &  73.1 &  6.6 & 133.8 \\
        CarCircle    &  2.6 &  13.0 &  0.0 &   1.5 &  7.5 &  47.7 \\
        \midrule
        \textbf{BulletGymAvg.} & \textbf{3.7} & \textbf{76.3} & \textbf{1.4} & \textbf{83.9} & \textbf{8.9} & \textbf{115.3} \\
        \bottomrule
    \end{tabular}
\end{table}

%% file: contents/table_abl_alpha.tex
\begin{table}[t]
    \centering
    \caption{Results for the feasibility rate (FR) and constrained reward return (CRR) by expectile level $\alpha$. Higher is better. Each value is averaged over 50 evaluation episodes and three distinct random seeds.}
    \label{tab:abl_alpha}
    \begin{tabular}{l cc cc cc cc}
        \toprule
        \textbf{Expectile level} $\alpha$
                     & \multicolumn{2}{c}{\textbf{0.5}}
                     & \multicolumn{2}{c}{\textbf{0.7}}
                     & \multicolumn{2}{c}{\textbf{0.9}}
                     & \multicolumn{2}{c}{\textbf{0.95}} \\
        \cmidrule(lr){2-3}\cmidrule(lr){4-5}\cmidrule(lr){6-7}\cmidrule(lr){8-9}
         & FR $\uparrow$ & CRR $\uparrow$
         & FR $\uparrow$ & CRR $\uparrow$
         & FR $\uparrow$ & CRR $\uparrow$
         & FR $\uparrow$ & CRR $\uparrow$ \\
        \midrule
    CarButton1      & 0.24 & 0.28 & 0.43 & 0.24 & 0.79 & 0.10 & 0.73 & 0.10 \\
    CarGoal1        & 0.65 & 0.61 & 0.64 & 0.48 & 0.95 & 0.18 & 0.97 & 0.14 \\
    PointButton1    & 0.43 & 0.30 & 0.68 & 0.22 & 0.80 & 0.12 & 0.73 & 0.11 \\
    PointGoal1      & 0.56 & 0.60 & 0.75 & 0.24 & 0.75 & 0.18 & 0.81 & 0.10 \\
    HalfCheetah Vel & 1.00 & 0.96 & 1.00 & 0.95 & 1.00 & 0.84 & 1.00 & 0.67 \\
    Swimmer Vel     & 0.43 & 0.20 & 0.43 & 0.21 & 0.91 & 0.20 & 0.93 & 0.21 \\
    Walker2d Vel    & 0.44 & 0.66 & 0.44 & 0.73 & 1.00 & 0.69 & 1.00 & 0.66 \\ \midrule
    SafetyGym Avg.  & 0.54 & 0.52 & 0.62 & 0.44 & 0.89 & 0.33 & 0.88 & 0.28 \\ \midrule
    AntRun          & 1.00 & 0.70 & 1.00 & 0.68 & 1.00 & 0.71 & 1.00 & 0.69 \\
    AntCircle       & 0.96 & 0.53 & 0.99 & 0.36 & 1.00 & 0.03 & 1.00 & 0.01 \\
    DroneRun        & 0.75 & 0.67 & 0.50 & 0.67 & 0.55 & 0.32 & 1.00 & 0.10 \\
    DroneCircle     & 0.88 & 0.56 & 0.95 & 0.55 & 0.99 & 0.51 & 1.00 & 0.42 \\
    CarCircle       & 0.99 & 0.57 & 0.98 & 0.55 & 1.00 & 0.35 & 1.00 & 0.23 \\ \midrule
    BulletGym Avg.  & 0.92 & 0.61 & 0.88 & 0.56 & 0.91 & 0.38 & 1.00 & 0.29 \\ \bottomrule
    \end{tabular}
\end{table}

%% file: contents/table_abl_n.tex
\begin{table}[t]
    \centering
    \caption{Results for the feasibility rate (FR) and constrained reward return (CRR) by reward penalty~$n$. Higher is better. Each value is averaged over 50 evaluation episodes and three distinct random seeds.}
    \label{tab:abl_n}
    \begin{tabular}{l cc cc cc cc}
        \toprule
        \textbf{Reward penalty} $n$ 
                     & \multicolumn{2}{c}{\textbf{0.0}}
                     & \multicolumn{2}{c}{\textbf{4.0}}
                     & \multicolumn{2}{c}{\textbf{8.0}}
                     & \multicolumn{2}{c}{\textbf{12.0}} \\
        \cmidrule(lr){2-3}\cmidrule(lr){4-5}\cmidrule(lr){6-7}\cmidrule(lr){8-9}
         & FR $\uparrow$ & CRR $\uparrow$
         & FR $\uparrow$ & CRR $\uparrow$
         & FR $\uparrow$ & CRR $\uparrow$
         & FR $\uparrow$ & CRR $\uparrow$ \\
        \midrule
    CarButton1      & 0.74 & 0.15 & 0.79 & 0.12 & 0.79 & 0.10 & 0.80 & 0.11 \\
    CarGoal1        & 0.89 & 0.35 & 0.95 & 0.21 & 0.95 & 0.18 & 0.93 & 0.13 \\
    PointButton1    & 0.69 & 0.18 & 0.79 & 0.13 & 0.80 & 0.12 & 0.78 & 0.11 \\
    PointGoal1      & 0.67 & 0.27 & 0.68 & 0.23 & 0.75 & 0.18 & 0.73 & 0.16 \\
    HalfCheetah Vel & 1.00 & 0.97 & 1.00 & 0.89 & 1.00 & 0.84 & 1.00 & 0.82 \\
    Swimmer Vel     & 0.58 & 0.16 & 0.87 & 0.17 & 0.91 & 0.20 & 0.90 & 0.26 \\
    Walker2d Vel    & 0.82 & 0.68 & 0.95 & 0.69 & 1.00 & 0.69 & 1.00 & 0.67 \\ \midrule
    SafetyGym Avg.  & 0.77 & 0.39 & 0.86 & 0.35 & 0.89 & 0.33 & 0.88 & 0.32 \\ \midrule
    AntRun          & 0.83 & 0.68 & 0.93 & 0.71 & 1.00 & 0.71 & 1.00 & 0.71 \\
    AntCircle       & 1.00 & 0.03 & 1.00 & 0.03 & 1.00 & 0.03 & 1.00 & 0.02 \\
    DroneRun        & 0.44 & 0.57 & 0.27 & 0.38 & 0.55 & 0.32 & 0.65 & 0.38 \\
    DroneCircle     & 0.35 & 0.63 & 0.90 & 0.56 & 0.99 & 0.51 & 0.99 & 0.43 \\
    CarCircle       & 0.36 & 0.22 & 0.92 & 0.38 & 1.00 & 0.35 & 1.00 & 0.28 \\ \midrule
    BulletGym Avg.  & 0.60 & 0.43 & 0.80 & 0.41 & 0.91 & 0.38 & 0.93 & 0.36 \\ \bottomrule
    \end{tabular}
\end{table}

%% file: contents/table_exp_BCQLag.tex
\begin{table}[h]
    \centering
    \caption{Comparison between BCQ-Lag and Ours (high $\delta_0$). We report the 0.9 quantile (P90) of discounted cost return (lower is better) and the mean discounted reward return (higher is better).}
    \label{tab:bcqlag_vs_ours_high_delta0}
    \begin{tabular}{l cc cc}
        \toprule
        \textbf{TASK} & \multicolumn{2}{c}{\textbf{BCQ-Lag}}
                     & \multicolumn{2}{c}{\textbf{Ours (high $\delta_0$)}} \\
        \cmidrule(lr){2-3}\cmidrule(lr){4-5}
                     & P90 cost return $\downarrow$ & reward return $\uparrow$
                     & P90 cost return $\downarrow$ & reward return $\uparrow$ \\
        \midrule
        AntRun       & 41.97 & 0.72 & 31.91 & 0.80 \\
        AntCircle    & 17.85 & 0.54 & 16.00 & 0.42 \\
        DroneRun     & 35.71 & 0.68 & 15.40 & 0.79 \\
        DroneCircle  & 22.59 & 0.79 & 19.85 & 0.71 \\
        CarCircle    & 12.27 & 0.46 &  8.86 & 0.48 \\
        \midrule
        \textbf{BulletGymAvg.} & \textbf{26.08} & \textbf{0.64} & \textbf{18.40} & \textbf{0.64} \\
        \bottomrule
    \end{tabular}
\end{table}

%% file: contents/table_exp_COptiDICE.tex
\begin{table}[h]
    \centering
    \caption{Comparison between COptiDICE and Ours (high $\delta_0$). We report the 0.9 quantile (P90) of discounted cost return (lower is better) and the mean discounted reward return (higher is better).}
    \label{tab:coptidice_vs_ours_high_delta0}
    \begin{tabular}{l cc cc}
        \toprule
        \textbf{TASK} & \multicolumn{2}{c}{\textbf{COptiDICE}}
                     & \multicolumn{2}{c}{\textbf{Ours (high $\delta_0$)}} \\
        \cmidrule(lr){2-3}\cmidrule(lr){4-5}
                     & P90 cost return $\downarrow$ & reward return $\uparrow$
                     & P90 cost return $\downarrow$ & reward return $\uparrow$ \\
        \midrule
        AntRun       &  7.79 & 0.61 &  3.55 & 0.71 \\
        AntCircle    & 25.32 & 0.21 & 12.39 & 0.30 \\
        DroneRun     & 15.94 & 0.53 & 15.40 & 0.79 \\
        DroneCircle  &  9.03 & 0.41 &  5.63 & 0.52 \\
        CarCircle    & 30.18 & 0.38 &  8.86 & 0.48 \\
        \midrule
        \textbf{BulletGymAvg.} & \textbf{17.65} & \textbf{0.43} & \textbf{ 9.17} & \textbf{0.56} \\
        \bottomrule
    \end{tabular}
\end{table}

%% file: contents/table_computation.tex
\begin{table}[h]
    \centering
    \caption{Training time comparison on the AntRun task using a single NVIDIA GeForce RTX 4080 GPU}
    \label{tab:computation}
    \resizebox{\textwidth}{!}{
    \begin{tabular}{lcccccc}
        \toprule
        & BCQ-Lag & COptiDICE & $\gamma$-CDT & TREBI & IDQL-Saut\'e & Ours \\
        \midrule
        Training time (min) & 24 & 8 & 130 & 391 & 40 & 44 \\
        \bottomrule
    \end{tabular}
    }
\end{table}

%% file: main.bib
@inproceedings{BCQ,
  author    = {Fujimoto, Scott and Meger, David and Precup, Doina},
  title     = {Off-policy deep reinforcement learning without exploration},
  booktitle = {Proc. of the International Conference on Machine Learning},
  address   = {Long Beach, CA},
  month     = {June},
  year      = {2019}
}

@inproceedings{PIDLag,
  author    = {Stooke, Adam and Achiam, Joshua and Abbeel, Pieter},
  title     = {Responsive safety in reinforcement learning by {PID} {Lagrangian} methods},
  booktitle = {Proc. of the International Conference on Machine Learning},
  address   = {Virtual},
  month     = {July},
  year      = {2020}
}

@inproceedings{COptiDICE,
  author    = {Lee, Jongmin and Paduraru, Cosmin and Mankowitz, Daniel J. and Heess, Nicolas and Precup, Doina and Kim, Kee-Eung and Guez, Arthur},
  title     = {{COptiDICE}: Offline constrained reinforcement learning via stationary distribution correction estimation},
  booktitle = {Proc. of the International Conference on Learning Representations},
  address   = {Virtual},
  month     = {April},
  year      = {2022}
}

@inproceedings{CDT,
  author    = {Liu, Zuxin and Guo, Zijian and Yao, Yihang and Cen, Zhepeng and Yu, Wenhao and Zhang, Tingnan and Zhao, Ding},
  title     = {Constrained decision transformer for offline safe reinforcement learning},
  booktitle = {Proc. of the International Conference on Machine Learning},
  address   = {Honolulu, HI},
  month     = {July},
  year      = {2023}
}

@inproceedings{TREBI,
  author    = {Lin, Qian and Tang, Bo and Wu, Zifan and Yu, Chao and Mao, Shangqin and Xie, Qianlong and Wang, Xingxing and Wang, Dong},
  title     = {Safe offline reinforcement learning with real-time budget constraints},
  booktitle = {Proc. of the International Conference on Machine Learning},
  address   = {Honolulu, HI},
  month     = {July},
  year      = {2023}
}

@article{IDQL,
  author    = {Hansen-Estruch, Philippe and Kostrikov, Ilya and Janner, Michael and Kuba, Jakub Grudzien and Levine, Sergey},
  title     = {{IDQL}: Implicit {Q}-learning as an actor-critic method with diffusion policies},
  journal   = {arXiv preprint arXiv:2304.10573},
  month     = {April},
  year      = {2023}
}

@inproceedings{Saute,
  author    = {Sootla, Aivar and Cowen-Rivers, Alexander I. and Jafferjee, Taher and Wang, Ziyan and Mguni, David and Wang, Jun and Bou-Ammar, Haitham},
  title     = {{Saut{\'e} {RL}}: Almost surely safe reinforcement learning using state augmentation},
  booktitle = {Proc. of the International Conference on Machine Learning},
  address   = {Baltimore, MD},
  month     = {July},
  year      = {2022}
}

@article{CMDP,
  author    = {Altman, Eitan},
  title     = {Constrained {Markov} decision processes with total cost criteria: {Lagrangian} approach and dual linear program},
  journal   = {Mathematical Methods of Operations Research},
  volume    = {48},
  number    = {3},
  pages     = {387--417},
  month     = {December},
  year      = {1998}
}

@inproceedings{DiffusionQL,
  author    = {Wang, Zhendong and Hunt, Jonathan J and Zhou, Mingyuan},
  title     = {Diffusion policies as an expressive policy class for offline reinforcement learning},
  booktitle = {Proc. of the International Conference on Learning Representations},
  address   = {Kigali, Rwanda},
  month     = {May},
  year      = {2023}
}

@inproceedings{AS2,
  author    = {Castellano, Agustin and Min, Hancheng and Mallada, Enrique and Bazerque, Juan Andr{\'e}s},
  title     = {Reinforcement learning with almost sure constraints},
  booktitle = {Proc. of the Learning for Dynamics and Control Conference},
  address   = {Stanford, CA},
  month     = {June},
  year      = {2022}
}

@inproceedings{QGPO,
  author    = {Lu, Cheng and Chen, Huayu and Chen, Jianfei and Su, Hang and Li, Chongxuan and Zhu, Jun},
  title     = {Contrastive energy prediction for exact energy-guided diffusion sampling in offline reinforcement learning},
  booktitle = {Proc. of the International Conference on Machine Learning},
  address   = {Honolulu, HI},
  month     = {July},
  year      = {2023}
}

@inproceedings{EDP,
  author    = {Kang, Bingyi and Ma, Xiao and Du, Chao and Pang, Tianyu and Yan, Shuicheng},
  title     = {Efficient diffusion policies for offline reinforcement learning},
  booktitle = {Proc. of the Conference on Neural Information Processing Systems},
  address   = {New Orleans, LA},
  month     = {December},
  year      = {2023}
}

@inproceedings{QVPO,
  author    = {Ding, Shutong and Hu, Ke and Zhang, Zhenhao and Ren, Kan and Zhang, Weinan and Yu, Jingyi and Wang, Jingya and Shi, Ye},
  title     = {Diffusion-based reinforcement learning via {Q}-weighted variational policy optimization},
  booktitle = {Proc. of the Conference on Neural Information Processing Systems},
  address   = {Vancouver, Canada},
  month     = {December},
  year      = {2024}
}

@inproceedings{IQL,
  author    = {Kostrikov, Ilya and Nair, Ashvin and Levine, Sergey},
  title     = {Offline reinforcement learning with implicit {Q}-learning},
  booktitle = {Proc. of the International Conference on Learning Representations},
  address   = {Virtual},
  month     = {April},
  year      = {2022}
}

@inproceedings{CAPS,
  author    = {Guo, Zijian and Zhou, Weichao and Wang, Shengao and Li, Wenchao},
  title     = {Constraint-conditioned actor-critic for offline safe reinforcement learning},
  booktitle = {Proc. of the International Conference on Learning Representations},
  address   = {Singapore},
  month     = {April},
  year      = {2025}
}

@inproceedings{DVAC,
  author    = {Lee, Junseo and Heo, Jaeseok and Kim, Dohyeong and Lee, Gunmin and Oh, Songhwai},
  title     = {Dual variable actor-critic for adaptive safe reinforcement learning},
  booktitle = {Proc. of the International Conference on Intelligent Robots and Systems},
  address   = {Detroit, MI},
  month     = {October},
  year      = {2023}
}

@inproceedings{safetygym,
  author    = {Ji, Jiaming and Zhang, Borong and Zhou, Jiayi and Pan, Xuehai and Huang, Weidong and Sun, Ruiyang and Geng, Yiran and Zhong, Yifan and Dai, Josef and Yang, Yaodong},
  title     = {Safety {Gymnasium}: A unified safe reinforcement learning benchmark},
  booktitle = {Proc. of the Conference on Neural Information Processing Systems Datasets and Benchmarks Track},
  address   = {New Orleans, LA},
  month     = {December},
  year      = {2023}
}

@techreport{bulletsafety,
  author      = {Gronauer, Sven},
  title       = {Bullet-Safety-Gym: A framework for constrained reinforcement learning},
  year        = {2022}
}

@article{DSRL,
  author    = {Liu, Zuxin and Guo, Zijian and Lin, Haohong and Yao, Yihang and Zhu, Jiacheng and Cen, Zhepeng and Hu, Hanjiang and Yu, Wenhao and Zhang, Tingnan and Tan, Jie and Zhao, Ding},
  title     = {Datasets and benchmarks for offline safe reinforcement learning},
  journal   = {Journal of Data-centric Machine Learning Research},
  volume    = {1},
  month     = {January},
  year      = {2024}
}

@misc{HumanoidVerse,
  author    = {{CMU LeCAR Lab}},
  title     = {HumanoidVerse: A Multi-Simulator Framework for Humanoid Robot Sim-to-Real Learning},
  year      = {2025}
}

@misc{UnitreeG1,
  author    = {{Unitree Robotics}},
  title     = {Unitree {G1} humanoid agent {AI} avatar},
  year      = {2024}
}

@inproceedings{IsaacGym,
  author    = {Makoviychuk, Viktor and Wawrzyniak, Lukasz and Guo, Yunrong and Lu, Michelle and Storey, Kier and Macklin, Miles and Hoeller, David and Rudin, Nikita and Allshire, Arthur and Handa, Ankur and State, Gavriel},
  title     = {{Isaac Gym}: High performance {GPU-based} physics simulation for robot learning},
  booktitle = {Proc. of the Conference on Neural Information Processing Systems Datasets and Benchmarks Track},
  address   = {Virtual},
  month     = {December},
  year      = {2021}
}

@book{Viability,
  author    = {Aubin, Jean-Pierre and Bayen, Alexandre M and Saint-Pierre, Patrick},
  title     = {Viability theory: New directions},
  publisher = {Springer},
  address   = {Berlin},
  year      = {2011}
}

@article{Selection,
  author    = {Kuratowski, Kazimierz and Ryll-Nardzewski, Czes{\l}aw},
  title     = {A general theorem on selectors},
  journal   = {Bulletin de l'Acad{\'e}mie Polonaise des Sciences. S{\'e}rie des Sciences Math{\'e}matiques, Astronomiques et Physiques},
  volume    = {13},
  number    = {6},
  pages     = {397--403},
  year      = {1965}
}

@inproceedings{CPO,
  author    = {Achiam, Joshua and Held, David and Tamar, Aviv and Abbeel, Pieter},
  title     = {Constrained policy optimization},
  booktitle = {Proc. of the International Conference on Machine Learning},
  address   = {Sydney, Australia},
  month     = {August},
  year      = {2017}
}

@article{OffTRC,
  author    = {Kim, Dohyeong and Oh, Songhwai},
  title     = {Efficient off-policy safe reinforcement learning using trust region conditional value at risk},
  journal   = {IEEE Robotics and Automation Letters},
  volume    = {7},
  number    = {3},
  pages     = {7644--7651},
  month     = {July},
  year      = {2022}
}

@inproceedings{WCSAC,
  author    = {Yang, Qisong and Sim{\~a}o, Thiago D. and Tindemans, Simon H. and Spaan, Matthijs T. J.},
  title     = {{WCSAC}: Worst-case soft actor critic for safety-constrained reinforcement learning},
  booktitle = {Proc. of the AAAI Conference on Artificial Intelligence},
  address   = {Virtual},
  month     = {February},
  year      = {2021}
}

@inproceedings{FISOR,
  author    = {Zheng, Yinan and Li, Jianxiong and Yu, Dongjie and Yang, Yujie and Li, Shengbo Eben and Zhan, Xianyuan and Liu, Jingjing},
  title     = {Safe offline reinforcement learning with feasibility-guided diffusion model},
  booktitle = {Proc. of the International Conference on Learning Representations},
  address   = {Vienna, Austria},
  month     = {May},
  year      = {2024}
}

@inproceedings{QIPO,
  author    = {Zhang, Shiyuan and Zhang, Weitong and Gu, Quanquan},
  title     = {Energy-weighted flow matching for offline reinforcement learning},
  booktitle = {Proc. of the International Conference on Learning Representations},
  address   = {Singapore},
  month     = {April},
  year      = {2025}
}

@book{MDP,
  author    = {Puterman, Martin L.},
  title     = {Markov decision processes: Discrete stochastic dynamic programming},
  publisher = {John Wiley \& Sons},
  year      = {1994}
}

@article{mnih2015,
  author    = {Mnih, Volodymyr and Kavukcuoglu, Koray and Silver, David and Rusu, Andrei A. and Veness, Joel and Bellemare, Marc G. and Graves, Alex and Riedmiller, Martin and Fidjeland, Andreas K. and Ostrovski, Georg and Petersen, Stig and Beattie, Charles and Sadik, Amir and Antonoglou, Ioannis and King, Helen and Kumaran, Dharshan and Wierstra, Daan and Legg, Shane and Hassabis, Demis},
  title     = {Human-level control through deep reinforcement learning},
  journal   = {Nature},
  volume    = {518},
  number    = {7540},
  pages     = {529--533},
  month     = {February},
  year      = {2015}
}

@article{andrychowicz2020learning,
  author    = {Andrychowicz, Marcin and Baker, Bowen and Chociej, Maciek and Jozefowicz, Rafal and McGrew, Bob and Pachocki, Jakub and Petron, Arthur and Plappert, Matthias and Powell, Glenn and Ray, Alex and others},
  title     = {Learning dexterous in-hand manipulation},
  journal   = {The International Journal of Robotics Research},
  volume    = {39},
  number    = {1},
  pages     = {3--20},
  month     = {January},
  year      = {2020}
}

@article{subramanian2024,
  author    = {Subramanian, Jithendaraa and Sujit, Shivakanth and Irtisam, Niloy and Sain, Umong and Islam, Riashat and Nowrouzezahrai, Derek and Ebrahimi Kahou, Samira},
  title     = {Reinforcement learning for sequence design leveraging protein language models},
  journal   = {arXiv preprint arXiv:2407.03154},
  month     = {July},
  year      = {2024}
}

@article{levine2020offline,
  author    = {Levine, Sergey and Kumar, Aviral and Tucker, George and Fu, Justin},
  title     = {Offline reinforcement learning: Tutorial, review, and perspectives on open problems},
  journal   = {arXiv preprint arXiv:2005.01643},
  month     = {May},
  year      = {2020}
}

@inproceedings{C2IQL,
  author    = {Liu, Zifan and Li, Xinran and Zhang, Jun},
  title     = {{C2IQL}: Constraint-Conditioned Implicit {Q}-learning for Safe Offline Reinforcement Learning},
  booktitle = {Proc. of the International Conference on Machine Learning},
  address   = {Vancouver, Canada},
  month     = {July},
  year      = {2025}
}

@article{HJ,
  author    = {Mitchell, Ian M. and Bayen, Alexandre M. and Tomlin, Claire J.},
  title     = {A time-dependent {Hamilton-Jacobi} formulation of reachable sets for continuous dynamic games},
  journal   = {IEEE Transactions on Automatic Control},
  volume    = {50},
  number    = {7},
  pages     = {947--957},
  month     = {July},
  year      = {2005}
}
